%% file: main.tex
\documentclass{arxiv_article}

\usepackage{microtype}
\usepackage{graphicx}
\usepackage{subcaption}
\usepackage{booktabs}
\usepackage{hyperref}

\usepackage{amsmath}
\usepackage{amssymb}
\usepackage{mathtools}
\usepackage{amsthm}
\usepackage{multirow}
\usepackage{xspace}
\usepackage{fancyvrb}
\usepackage{array}
\usepackage{tabularx}
\usepackage{ragged2e}

\usepackage{colortbl}
\usepackage{xcolor}

\usepackage{adjustbox}
\usepackage{nicematrix}
\usepackage{makecell}
\usepackage{enumitem}
\usepackage{wrapfig}
\usepackage{float}
\usepackage{fvextra}
\usepackage{siunitx}

\usepackage[most]{tcolorbox}
\usepackage{listings}
\definecolor{keywordcolor}{rgb}{0.0, 0.1, 0.6}   
\definecolor{tacticcolor}{rgb}{0.0, 0.1, 0.6}    
\definecolor{commentcolor}{rgb}{0.1, 0.5, 0.1}   
\definecolor{symbolcolor}{rgb}{0.0, 0.1, 0.6}    
\definecolor{sortcolor}{rgb}{0.0, 0.1, 0.6}      
\definecolor{attributecolor}{rgb}{0.7, 0.1, 0.1} 

\tcbset{
    commonstyle/.style={
        enhanced,
        breakable,
        boxrule=1pt,
        arc=2mm,
        fonttitle=\bfseries\sffamily,
        before skip=1.5em,
        after skip=1.5em,
    }
}
\newtcolorbox{promptbox}[1]{commonstyle, title={#1}, colback=black!2, colframe=black!60, boxrule=0.5pt, arc=1mm, before skip=0.8em, after skip=0.8em, fontupper=\small\ttfamily, before upper={\raggedright}}

\theoremstyle{plain}

\theoremstyle{definition}

\theoremstyle{remark}

\definecolor{lightpink}{rgb}{1,0.9,0.9}
\definecolor{lightblue}{rgb}{0.8,0.9,1.0}

\newcolumntype{C}[1]{>{\centering\arraybackslash}p{#1}}
\definecolor{oatpink}{HTML}{FDE2E4}
\definecolor{mypurple}{HTML}{4A148C}

\renewcommand\affiliationformat[2][]{ {\footnotesize $^{#1}$#2} }
\title{LatentCommBench: Benchmarking and Diagnosing Latent Communication in Multi-Agent LLM Systems}
\author[1]{Yicheng Tao}
\author[1]{Yitian Wang}
\author[1]{Haotian Liu}
\author[1, 2, 3]{Hongteng Xu\thanks{Corresponding author. Email hongtengxu@ruc.edu.cn}}
\affiliation[1]{Gaoling School of Artificial Intelligence, Renmin University of China}
\affiliation[2]{Beijing Key Laboratory of Research on Large Models and Intelligent Governance}
\affiliation[3]{Engineering Research Center of Next-Generation Intelligent Search and Recommendation, MOE}

\begin{document}
\abstract{
While latent communication allows agents built on large language models to exchange hidden states or key-value caches instead of decoded text, its advantage over single-model inference and text communication remains unclear.
Although existing studies report accuracy gains and speedups, these gains are difficult to interpret, primarily because the evaluations lack consistent reference baselines, unified cost accounting, and causal attribution of message content.
In this study, we introduce \textbf{LatentCommBench}, an evaluation benchmark with targeted mechanism analyses that compares seven representative training-free and learned latent communication methods. 
Experiments are conducted in two distinct settings: \textbf{shared-input collaboration} and \textbf{private-evidence transfer}.
Specifically, we report task performance together with end-to-end latency and communication payload, thereby placing accuracy and efficiency under a unified accounting.
Under these controlled comparisons, no latent method surpasses the single-model or text-based baselines in average score in either setting, and the top-performing learned interface trails text communication between the same agents by 11.81 points while transmitting approximately 12,700 times its payload.
Furthermore, targeted mechanism analyses identify four factors that partially explain these shortfalls, i.e., receivers that largely ignore sample-specific message content, contextual contamination from transferred caches, numerical fragility of continuous recursion, and a low signal-to-noise ratio of the transmitted evidence.
These findings call for text-anchored and causally verified evaluation of latent communication in scenarios where multi-agent collaboration is itself beneficial, and provide guidance for designing future latent channels.
Code: \href{https://github.com/timechess/LatentCommBench}{https://github.com/timechess/LatentCommBench}.
}

\maketitle

\input{sections/introduction.tex}
\input{sections/related_works.tex}
\input{sections/evaluation.tex}
\input{sections/experiments.tex}
\input{sections/ablation.tex}
\input{sections/discussion.tex}

\bibliography{refs}


\clearpage
\appendix
\input{sections/appendix.tex}

\end{document}

%% file: sections/introduction.tex
\section{Introduction}
\label{sec:introduction}

Multi-agent systems (MAS) built on large language models (LLMs) conventionally coordinate through natural language messages~\citep{du2023improving,li2023camel,wu2024autogen,hong2024metagpt}.
While text communication is human-readable and model-agnostic, autoregressive decoding and re-encoding across agents incur substantial inference latency~\citep{liu2026beyond}.
To bypass this discrete bottleneck, latent communication has emerged as a compelling alternative, exchanging continuous hidden states or key-value (KV) caches directly between agents.
Existing approaches broadly fall into two categories: $i)$ training-free methods that reuse, prune, or compress KV working memory and continuous states~\citep{zou2025latentmas,shi2026kvcomm,zhang2026task,rossi2026receiver}; and $ii)$ learned interfaces that project sender computations into a receiver during inference~\citep{fu2026cache,chen2026see,wu2026draft,du2026enabling,zheng2025thought,chen2026condenseflow}.

Despite encouraging gains reported in prior studies, the practical utility of latent communication remains unclear, primarily because \textit{existing evaluations lack consistent reference baselines, unified cost accounting, and causal verification of message content.}
\begin{itemize}[leftmargin=*]
    \item \textbf{Task visibility and baselines vary widely across evaluations.} When agents share the same input problem, a single model already accesses the full context, confounding multi-agent gains with extra inference compute or sampling variance~\citep{wang2024rethinking,li2024more}. Conversely, under disjoint private evidence, prior setups often expose the query to senders beforehand or pre-filter supporting passages, masking the retrieval burden placed on the communication channel.
    \item \textbf{Efficiency comparisons omit bandwidth overhead.} Replacing text decoding avoids token-generation latency but requires serializing and transferring high-dimensional, multi-layer tensors whose byte footprint dwarfs plain text~\citep{liu2024cachegen}.
    \item \textbf{Aggregate accuracy masks whether transmitted states are causally used.} Recent audits demonstrate that performance shifts after ingesting external caches often stem from static interface conditioning or regularization biases rather than sample-specific message content~\citep{cheng2026does,zhang2026latent,wu2026draft}.
\end{itemize}

To establish a rigorous and diagnostic standard, we introduce \textbf{LatentCommBench}, evaluating seven representative latent communication methods alongside matched single-model and text-based baselines under unified settings.
Specifically, our benchmark covers \textbf{LatentMAS}~\citep{zou2025latentmas}, \textbf{KITE}~\citep{zhang2026task}, \textbf{KVComm}~\citep{shi2026kvcomm}, \textbf{CacheBack}~\citep{rossi2026receiver}, \textbf{C2C}~\citep{fu2026cache}, \textbf{DenseComm}\footnote{Shorthand for the method proposed in \emph{See What I See, Know What I Think: Dense Latent Communication Across Heterogeneous Agents}~\citep{chen2026see}.}~\citep{chen2026see}, and \textbf{Draft-KV}~\citep{wu2026draft} across two complementary regimes: 
\begin{itemize}[leftmargin=*]
    \item \textbf{Shared-Input Collaboration}, where all agents observe the same problem across GSM8K~\citep{cobbe2021training}, MATH-500~\citep{hendrycks2021measuring,lightman2024let}, HumanEval+, MBPP+~\citep{chen2021evaluating,austin2021program,evalplus}, ARC-C~\citep{clark2018think}, and MMLU-Redux~\citep{hendrycks2021mmlu,gema-etal-2025-done}.
    \item \textbf{Private-Evidence Transfer}, where evidence with distractors is partitioned between two query-blind senders while the receiver holds only the query across HotpotQA~\citep{yang-etal-2018-hotpotqa}, MuSiQue~\citep{trivedi-etal-2022-musique}, and QASPER~\citep{dasigi-etal-2021-dataset}.
\end{itemize}

To our surprise, the evaluated latent methods demonstrate no advantage over the single-model baseline or the identical-agent text workflow.
In shared-input collaboration, the strongest learned interface (DenseComm) trails the two-agent text workflow by 11.81 points (69.45 versus 81.27) while transmitting roughly $12{,}700\times$ more bytes; in private-evidence transfer, the strongest latent channel (CacheBack) trails the full-context single model by 10.38 F1 points (31.71 versus 42.10), whereas text reports incur a gap of only 1.69 points.

Beyond benchmarking aggregate scores, we trace the lifecycle of a latent message to diagnose why continuous channels underperform text, uncovering four systematic failure mechanisms: 
\begin{itemize}[leftmargin=*]
    \item \textbf{Content insensitivity}, where zeroing messages preserves accuracy and cross-question swaps are indistinguishable from resampling noise for every evaluated method except Draft-KV.
    \item \textbf{Contextual contamination}, where inherited latent KV entries actively degrade the receiver, such that masking them in LatentMAS doubles macro-average accuracy from 36.5\% to 72.0\% (and removing latent steps in CacheBack lifts average F1 from 31.89 to 38.42).
    \item \textbf{Numerical fragility}, where continuous recursion amplifies minor floating-point variations by $40\times$--$70\times$ over single-pass noise.
    \item \textbf{Low evidence signal-to-noise ratio}, where distractors consume the majority of transmitted payload under private evidence.
\end{itemize}

Taken together, LatentCommBench establishes unified single-model and text anchors, standardized latency and payload accounting, and a mechanistic diagnostic suite, thereby providing concrete empirical criteria for evaluating and designing future latent communication channels.
For example, informed by these findings, subsequent work could replace contaminative unsupervised latent recursion with latent reasoning under dedicated supervision, and incorporate dynamic gating mechanisms to enhance robustness in noisy environments.

\begin{figure}[!t]
    \centering
    \includegraphics[width=\linewidth]{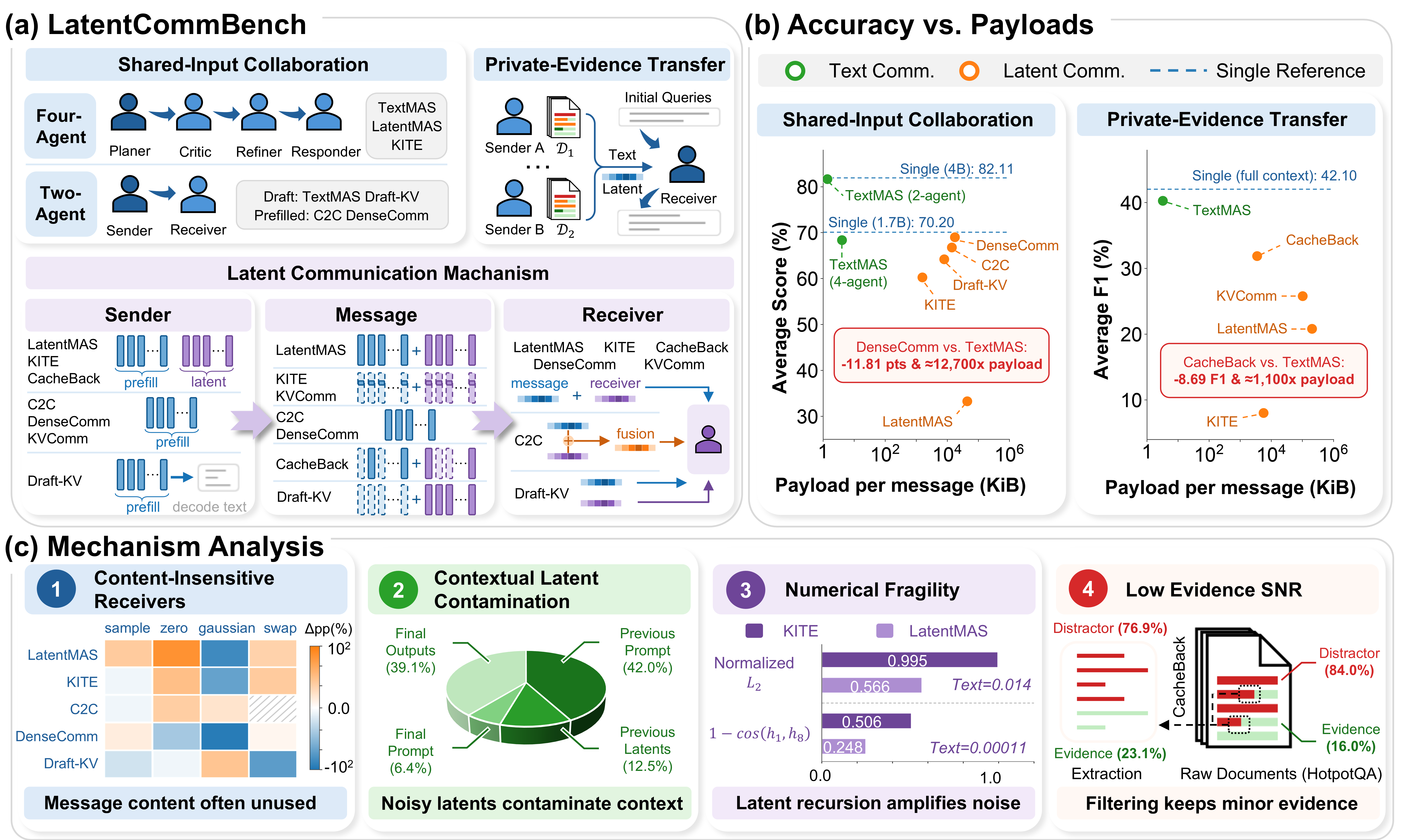}
    \caption{(a) An illustration of the LatentCommBench evaluation protocols and the evaluated latent communication mechanisms (Section~\ref{sec:evaluation}). 
    (b) Experimental results of the benchmark evaluation, comparing accuracy and payloads of different communication methods under two settings (Section~\ref{sec:experiments}). 
    (c) Four factors discovered in mechanism analysis that partially explain the shortfalls of existing latent communication methods (Section~\ref{sec:diagnostics}).}
    \label{fig:main}
\end{figure}

%% file: sections/related_works.tex
\section{Related Work}
\label{sec:related_work}

\subsection{From Text to Latent Communication}
Early latent alternatives to natural-language multi-agent debate relax the discrete token bottleneck directly at the message boundary.
CIPHER~\citep{pham2024let} replaces sampled tokens with expectation-weighted token embeddings, \citet{ramesh2025communicating} inject intermediate sender activations at a chosen receiver layer, and \citet{tang2025augmenting} augment text messages with hidden-state trajectories.
In parallel, single-model latent reasoning methods such as Coconut~\citep{hao2024training}, CODI~\citep{shen2025codi}, and ReGuLaR~\citep{wang2026regular} demonstrate that continuous hidden states can propagate reasoning without decoded tokens~\citep{tan2025think}, motivating the latent recursion adopted by multi-agent protocols.
Building on these ideas, recent methods exchange hidden states or KV caches across agents~\citep{du2026enabling,zheng2025thought,peng2026statebridge,rossi2026latent,liu2026dual,chen2026condenseflow}, alongside initial efforts to systematize latent communication channels~\citep{liu2026beyond,wenzel2026latent}.

Because existing methods span distinct topologies, backbones, and training regimes, we select seven representative approaches covering training-free cache reuse, learned interfaces, and selective compression.
Table~\ref{tab:methods} provides an overview of the methods, and their principles are shown below.

\paragraph{Training-Free Latent Recursion and KV Working Memory.}
To enable continuous collaboration without parameter updates, \textbf{LatentMAS}~\citep{zou2025latentmas} feeds last-layer hidden states autoregressively across latent steps and relays full-layer KV caches across agents as shared working memory.
To curb the bandwidth cost of full-layer transfer, \textbf{KITE}~\citep{zhang2026task} restricts both KV working memory and latent recursion to a single calibrated communication layer selected via distortion minimization.

\paragraph{Learned Latent Interfaces.}
Learned interfaces rest on the premise that lightweight projections can align representation spaces across heterogeneous frozen models~\citep{moschella2023relative,huh2024prh}.
Specifically, \textbf{C2C}~\citep{fu2026cache} trains cross-model projectors and gated fusion to modulate the receiver's KV cache from sender states, while \textbf{DenseComm}~\citep{chen2026see} performs dense cross-model KV alignment so receivers can ingest sender context without seeing the source input.
Emphasizing parameter efficiency and causal faithfulness, \textbf{Draft-KV}~\citep{wu2026draft} projects the KV states of a sender's answer draft into a gated side-memory branch.
In our benchmark, all three interfaces keep the backbones frozen and share a unified task-specific training pool, isolating the effect of the communication module from backbone adaptation.

\paragraph{Selective Compression for Private-Evidence Transfer.}
When distributed evidence and distractors render full-KV transfer prohibitive, recent methods compress the payload along two orthogonal axes.
\textbf{KVComm}~\citep{shi2026kvcomm} prunes along the \emph{layer dimension} for query-agnostic contexts, transmitting raw KV pairs only at high-importance layers.
Conversely, \textbf{CacheBack}~\citep{rossi2026receiver} compresses along the \emph{token dimension} for multi-sender long contexts, conditioning sender-side token selection on feedback from the receiver's query.

\begin{table}[t]
    \centering
    \small
    \setlength{\tabcolsep}{6pt}       
    \renewcommand{\arraystretch}{1.15}
    \caption{Overview of the seven evaluated methods. \textbf{Heterogeneous Support} indicates whether communication between heterogeneous model architectures is supported. \textbf{Sender Behavior} denotes the sender's pre-communication operation: \textbf{P} (Prefill), \textbf{LR} (Latent Recursion), and \textbf{D} (Draft Decoding).}
    \label{tab:methods}
    \begin{tabular}{@{}l c c c l l@{}}
    \toprule
    \textbf{Method} & 
    \makecell{\textbf{Training-}\\\textbf{Free}} & 
    \makecell{\textbf{Heterogeneous}\\\textbf{Support}} & 
    \makecell{\textbf{Sender}\\\textbf{Behavior}} & 
    \makecell{\textbf{Transmitted}\\\textbf{Message}} & 
    \makecell{\textbf{Receiver}\\\textbf{Mechanism}} \\
    \midrule
    LatentMAS & \checkmark & -- & P \& LR & KV Caches           & KV Concatenation \\
    KITE      & \checkmark & -- & P \& LR & Selected KV Caches  & KV Concatenation \\
    KVComm    & \checkmark & -- & P       & Selected KV Caches  & KV Concatenation \\
    CacheBack & \checkmark & -- & P \& LR & Selected Embeddings & Input-Embedding Concatenation \\
    \midrule %
    C2C       & -- & \checkmark & P & KV Caches           & KV Fusion \\
    DenseComm & -- & \checkmark & P & Projected KV Caches & KV Concatenation \\
    Draft-KV  & -- & \checkmark & D & Selected KV Caches  & Gated KV Cross-Attention \\
    \bottomrule
    \end{tabular}
\end{table}

\subsection{Causal Audits of Latent Communication}
Recent diagnostic studies question whether aggregate accuracy gains in latent communication reflect sample-specific message transfer.
Through message-replacement audits at the sender--receiver boundary, \citet{zhang2026latent} show that positive average gains often mask near-zero or negative content value on individual instances.
Similarly, \citet{cheng2026does} find that relayed KV caches are causally required only when receivers lack private evidence, whereas gains on shared-input tasks stem largely from interface conditioning rather than transmitted thoughts.
Evaluating prior learned adapters, \citet{wu2026draft} further observe that substituting unrelated sender messages barely alters accuracy despite apparent gains over a standalone receiver.
These findings motivate the counterfactual interventions and internal attribution analyses in Section~\ref{sec:diagnostics}.

%% file: sections/evaluation.tex
\section{Benchmark Design}
\label{sec:evaluation}

As aforementioned, we organize LatentCommBench around input visibility into two settings: shared-input collaboration and private-evidence transfer.
We use single model (Single) and textual multi-agent system (TextMAS) as anchored baselines for each setting.
Rather than evaluating all seven methods across both settings, we made a targeted selection based on method compatibility and target scenarios.
For shared-input collaboration, we evaluate LatentMAS~\citep{zou2025latentmas}, KITE~\citep{zhang2026task}, C2C~\citep{fu2026cache}, DenseComm~\citep{chen2026see} and Draft-KV~\citep{wu2026draft}.
For private-evidence transfer, we evaluate LatentMAS~\citep{zou2025latentmas}, KITE~\citep{zhang2026task}, KVComm~\citep{shi2026kvcomm} and CacheBack~\citep{rossi2026receiver}.

\subsection{Shared-Input Collaboration}
\label{sec:eval-shared}

Let $x$ denote the public task input containing the problem statement and any candidate options or program interfaces, accessible to every participating agent.
This setting spans mathematical reasoning~\citep{cobbe2021training, hendrycks2021measuring,lightman2024let}, scientific question answering~\citep{clark2018think}, general multiple-choice QA~\citep{hendrycks2021mmlu,gema-etal-2025-done}, and code generation~\citep{chen2021evaluating,austin2021program,evalplus}.

\paragraph{Reference Baselines.}
Single generates an answer directly from $x$.
The four-agent TextMAS executes a sequential workflow (consisting of planner, critic, refiner, and responder), where the first three agents produce natural-language messages conditioned on $x$ and all preceding messages before the responder predicts the final answer as follows:
\[
m_i = f_i(x, m_{<i}), \quad i = 1, 2, 3,
\qquad
\hat{y} = f_4(x, m_1, m_2, m_3),
\]
where $f_i$ denotes the $i$-th agent, $m_i$ denotes its text message, $m_{<i}$ denotes all preceding messages, and $\hat{y}$ is the final prediction.
To provide an identical-agent text reference for two-agent learned interfaces, we also construct a two-agent TextMAS mirroring the Draft-KV workflow, in which the sender generates a natural-language draft and the receiver answers conditioned on $x$ and that draft.

\paragraph{Training-Free Latent Methods.}
LatentMAS and KITE retain the four-agent topology while replacing intermediate text decoding with continuous hidden-state recursion.
LatentMAS forwards the accumulated full-layer KV cache (spanning both prompts and latent positions) to the next agent, which inherits this cache before encoding its own prompt.
KITE transfers KV states exclusively at a calibrated communication layer and restricts latent recursion to that layer onward, with the fourth agent decoding the final text answer in both methods.

\paragraph{Learned Latent Interfaces.}
C2C, DenseComm, and Draft-KV follow a two-agent sender--receiver topology.
C2C aligns the sender's cache across token and layer dimensions and injects it into the receiver's cache via gated fusion.
DenseComm projects the sender's cache into the receiver's representation space as external context attended alongside $x$.
Draft-KV generates a text reasoning draft on the sender and routes the KV states at draft positions through projections and a gated branch into the receiver.

\subsection{Private-Evidence Transfer}
\label{sec:eval-private}

Consider an instance with a query $q$ and an evidence set $\mathcal{D}$.
We partition $\mathcal{D}$ sequentially by document count into two disjoint subsets $\mathcal{D}_1$ and $\mathcal{D}_2$ assigned to independent senders $S_1$ and $S_2$, while the receiver $R$ observes only $q$:
\[
\mathcal{D}_1 \cap \mathcal{D}_2 = \varnothing, \qquad \mathcal{D}_1 \cup \mathcal{D}_2 = \mathcal{D},
\qquad \mathcal{O}_{S_i} = \mathcal{D}_i, \qquad \mathcal{O}_R = q,
\]
where $\mathcal{O}_{S_i}$ and $\mathcal{O}_R$ denote the observations of sender $S_i$ and receiver $R$, respectively.

This formulation evaluates whether query-blind senders can preserve sufficient task-agnostic semantics without knowing $q$ in advance, and whether $R$ can aggregate complementary evidence across independent sources. 
For instance, in two-hop reasoning, $\mathcal{D}_1$ may state only that ``Project Orion was founded by Dr.\ Elena Vance'' while $\mathcal{D}_2$ states that ``Dr.\ Elena Vance is based in Zurich,'' requiring $R$ to synthesize latent messages from both $S_1$ and $S_2$ to answer $q$ (``Where is the founder of Project Orion based?''). 
This partitioned-evidence, asymmetric QA paradigm is widely adopted in prior multi-agent and latent communication studies~\citep{zhu-etal-2024-fanoutqa,shi2026kvcomm,rossi2026receiver,liu2026dual,wu2026draft}. 
HotpotQA and MuSiQue retain all supporting and distractor documents, whereas QASPER treats the abstract and each body section as individual evidence units.

\paragraph{Reference Baselines.}
Single receives both $q$ and $\mathcal{D}$ directly as a full-context upper reference.
In TextMAS, the two senders independently write text summaries from $\mathcal{D}_1$ and $\mathcal{D}_2$ without seeing $q$, and $R$ answers from $q$ and both reports.

\paragraph{Training-Free Latent Methods.}
We adapt LatentMAS and KITE to a two-sender fan-in topology.
Each sender encodes $\mathcal{D}_i$ and executes latent recursion, transmitting either the full KV cache (LatentMAS) or the calibrated single-layer KV states (KITE). $R$ concatenates both incoming caches in sender order, encodes $q$, and decodes the answer.

\paragraph{Selective Compression Methods.}
In KVComm, each sender encodes $\mathcal{D}_i$ in a single forward pass and transmits full KV caches for benchmark-calibrated layers alongside sparse representations for unselected layers, using a shared layer selection across both senders.
In CacheBack, both senders encode $\mathcal{D}_i$ and perform latent reasoning. $R$ issues $q$ as feedback to select the most relevant source positions. The transmitted representations consist of selected tokens' input embeddings and last-layer hidden states from latent reasoning. After norm alignment, $R$ concatenates these representations and supplies them alongside $q$ through \texttt{inputs\_embeds}, re-encoding them to generate the answer.

\subsection{Metrics}
\label{sec:eval-metrics}

We report accuracy on GSM8K, MATH-500, ARC-C, and MMLU-Redux, pass@1 on HumanEval+ and MBPP+, and exact match (EM) and F1 on HotpotQA, MuSiQue, and QASPER.
To evaluate system efficiency, we measure communication payload in KiB and end-to-end latency in GPU-seconds per example, as detailed in Section~\ref{sec:setup}.

%% file: sections/experiments.tex
\section{Experiments}
\label{sec:experiments}

\subsection{Experimental Setup}
\label{sec:setup}

\textbf{Backbones.}
Under shared-input collaboration, four-agent workflows use Qwen3-1.7B~\citep{yang2025qwen3} for all agents, while two-agent workflows pair a Qwen3-4B sender with a Qwen3-1.7B receiver. We report both Single (1.7B) and Single (4B) as references.
Under private-evidence transfer, all methods use Qwen3-4B.
Every Qwen3 backbone runs in non-thinking mode across all experiments.

\textbf{Decoding.}
Each agent uses a maximum generation length of 2048 tokens without input truncation, except that sender drafts in Draft-KV and two-agent TextMAS are capped at 512 tokens.
Shared-input collaboration uses sampling ($T=0.6$, top-$p=0.95$), whereas private-evidence transfer uses greedy decoding.

\textbf{Method Configurations.}
LatentMAS, KITE, and CacheBack use 40 latent reasoning steps per agent.
Following~\citet{zhang2026task}, KITE calibrates layer selection on 300 MedQA~\citep{jin2020disease} and 50 GSM8K training examples, yielding zero-indexed communication layers 15 (Qwen3-1.7B) and 17 (Qwen3-4B).
Following the official Draft-KV configuration, sender layers $\{23, 26, 29, 32\}$ of 36 (64\%--89\% depth) map to receiver layers $\{16, 19, 21, 23\}$ of 28 (57\%--82\% depth).
KVComm sets the layer retention ratio to 0.5 with per-benchmark calibration on one sampled example ($\alpha = 0.8$, $\mu = 0.5$, $\sigma = 10$), and CacheBack sets its compression factor to 2.

\textbf{Training Protocol.}
All trainable interfaces freeze the backbone models and optimize only the communication projections and gating parameters.
Each method retains its native training stages and objectives, including OpenHermes-2.5~\citep{OpenHermes} for general alignment or cache reconstruction, while task-specific training is unified on a shared pool of ARC-Easy and ARC-Challenge.
During this stage, C2C and DenseComm train on identical filtered receiver trajectories, whereas Draft-KV retains its native draft construction and classification supervision.
At test time, every method is scored from parsed generated text or code execution, with full training details provided in Appendix~\ref{sec:training-details}.

\textbf{Implementation and Cost Measurement.}
All experiments run in BF16 precision using HuggingFace Transformers on two NVIDIA A100-SXM4-80GB GPUs with a batch size of 32.
Latency is reported in GPU-seconds per example (total measured GPU time divided by sample count), inclusive of tensor serialization and transfer overhead.
Communication payload sums all communication hops per example in UTF-8 bytes for text and raw BF16 tensor bytes for continuous states or KV caches.

\subsection{Main Results}
\label{sec:main-results}

\input{table/shared.tex}

\textbf{Shared-Input Performance.}
As presented in Table~\ref{tab:reasoning-qwen}, no latent method surpasses either Single (1.7B) or its matched TextMAS baseline in average score.
In the four-agent workflow, LatentMAS drops 36.87 points below Single (1.7B); KITE recovers most of this deficit via single-layer transfer yet still trails the four-agent TextMAS by 7.89 points.
In the two-agent workflow, text drafts lift the Qwen3-1.7B receiver from 70.20 to 81.27, matching the Qwen3-4B sender.
Although task-specific training is conducted on the ARC pool, these learned interfaces show no clear advantage on in-distribution ARC-C over out-of-domain math and coding tasks—failing to meaningfully surpass the standalone 1.7B receiver or narrow the gap to TextMAS.
These results indicate that the receiver can exploit sender guidance when transmitted as text, whereas current latent interfaces disrupt the receiver's native computation.

\textbf{Shared-Input Resource Cost.}
Although four-agent TextMAS incurs the highest latency (4.82 GPU-seconds), it requires only 12.11 KiB of payload.
LatentMAS and KITE run faster than TextMAS yet remain slower than Single (1.7B), while inflating payload by approximately $10{,}700\times$ and $380\times$ relative to TextMAS.
In the two-agent setting, C2C and DenseComm reduce latency below the text draft (0.49 and 0.59 versus 1.28 GPU-seconds), but all three learned interfaces transmit $5{,}800\times$ to $12{,}700\times$ more data than its 1.37 KiB text message.
Thus, latent speedups in shared-input tasks come at the expense of orders-of-magnitude larger payloads and lower accuracy.

Additional experiments on other model families are presented in Appendix~\ref{sec:additional_experiments}.
\input{table/private.tex}

\textbf{Private-Evidence Performance.}
As summarized in Table~\ref{tab:information-qwen}, TextMAS achieves an average F1 of 40.40 despite query-blind senders and full distractor retention, approaching the full-context Single reference.
Every latent method degrades substantially, particularly on HotpotQA and MuSiQue where multi-hop integration across documents is required.
CacheBack performs best among latent channels due to query-guided token selection, yet still trails Single by 10.38 F1 points and TextMAS by 8.69 points.

\textbf{Private-Evidence Resource Cost.}
Long multi-document contexts further amplify latent bandwidth overhead.
LatentMAS and KVComm transmit roughly 394 MiB and 198 MiB per example ($62{,}300\times$ and $31{,}300\times$ the 6.47 KiB of TextMAS), while single-layer KITE and token-compressed CacheBack still exceed text payloads by three orders of magnitude.
While latent channels decode faster than TextMAS, LatentMAS and CacheBack remain slower than full-context Single, and the speedups of KITE and KVComm incur severe accuracy losses.
Consequently, none of the evaluated latent channels offers a viable accuracy--efficiency trade-off over text reports.

%% file: table/shared.tex
\begin{table}[t]
\centering
\caption{Performance comparison under shared-input collaboration using Qwen3 backbones. Task scores report the mean and standard deviation over 3 runs. Avg, $\Delta$, Latency, and Payload report seed means. $^\dagger$ marks methods with trained communication modules (frozen backbones). Avg is the unweighted mean of the six task scores, and $\Delta$ is its difference from Single (1.7B). Latency (GPU-seconds) and Payload (KiB) are averaged per example. Bold marks the best mean score among communication methods within each workflow.}
\label{tab:reasoning-qwen}

\begingroup
\renewcommand{\arraystretch}{1.15}
\setlength{\tabcolsep}{2pt}
\footnotesize
\newcommand{\tabmeanstd}[2]{#1\textsubscript{\tiny$\pm#2$}}
\newcommand{\pos}[1]{\textcolor{teal!85!black}{$+$#1}}
\newcommand{\negv}[1]{\textcolor{red!75!black}{$-$#1}}
\newcommand{\grp}[1]{\multicolumn{11}{@{}l}{\textit{#1}} \\[1pt]}

\begin{tabular*}{\textwidth}{@{\extracolsep{\fill}}lcccccccrrr@{}}
\toprule
& \multicolumn{6}{c}{Task performance ($\uparrow$)} & \multicolumn{2}{c}{Average ($\uparrow$)} & \multicolumn{2}{c}{Cost ($\downarrow$)} \\
\cmidrule(lr){2-7}\cmidrule(lr){8-9}\cmidrule(l){10-11}
Method & GSM8K & MATH-500 & HumanEval+ & MBPP+ & ARC-C & MMLU-Redux & Avg & $\Delta$ & Latency & Payload \\
\midrule
\grp{Single-model references}
Single (1.7B) & \tabmeanstd{79.78}{0.52} & \tabmeanstd{70.67}{0.34} & \tabmeanstd{63.62}{0.29} & \tabmeanstd{55.20}{0.76} & \tabmeanstd{83.67}{0.40} & \tabmeanstd{68.23}{0.28} & 70.20 & -- & 0.74 & -- \\
Single (4B)   & \tabmeanstd{91.28}{0.22} & \tabmeanstd{81.73}{0.25} & \tabmeanstd{79.88}{1.72} & \tabmeanstd{67.37}{0.12} & \tabmeanstd{92.49}{0.07} & \tabmeanstd{79.90}{0.12} & 82.11 & -- & 1.07 & -- \\

\midrule
\grp{Four-agent sequential workflow (1.7B)}
TextMAS   & \textbf{\tabmeanstd{79.20}{0.82}} & \textbf{\tabmeanstd{68.80}{1.07}} & \textbf{\tabmeanstd{59.55}{2.74}} & \textbf{\tabmeanstd{49.03}{0.25}} & \textbf{\tabmeanstd{84.04}{0.60}} & \textbf{\tabmeanstd{66.48}{0.11}} & \textbf{67.85} & \negv{2.34} & 4.82 & 12.11 \\
LatentMAS & \tabmeanstd{45.87}{0.27} & \tabmeanstd{23.93}{0.25} & \tabmeanstd{24.59}{2.01} & \tabmeanstd{26.10}{1.59} & \tabmeanstd{47.98}{0.42} & \tabmeanstd{31.50}{0.51} & 33.33 & \negv{36.87} & 2.14 & 129,655.02 \\
KITE      & \tabmeanstd{58.66}{0.83} & \tabmeanstd{62.80}{1.34} & \tabmeanstd{54.27}{1.80} & \tabmeanstd{37.57}{2.06} & \tabmeanstd{82.20}{0.58} & \tabmeanstd{64.26}{0.19} & 59.96 & \negv{10.24} & 1.03 & 4,631.63 \\
\midrule
\grp{Two-agent workflow (4B $\rightarrow$ 1.7B)}
TextMAS             & \textbf{\tabmeanstd{91.53}{0.07}} & \textbf{\tabmeanstd{76.13}{0.66}} & \textbf{\tabmeanstd{78.46}{1.60}} & \textbf{\tabmeanstd{70.28}{0.54}} & \textbf{\tabmeanstd{92.55}{0.18}} & \textbf{\tabmeanstd{78.64}{0.11}} & \textbf{81.27} & \pos{11.07} & 1.28 & 1.37 \\
C2C$^\dagger$       & \tabmeanstd{76.75}{0.72} & \tabmeanstd{67.07}{2.38} & \tabmeanstd{56.50}{3.04} & \tabmeanstd{54.50}{0.78} & \tabmeanstd{82.22}{0.28} & \tabmeanstd{63.82}{0.20} & 66.81 & \negv{3.38} & 0.49 & 13,594.68 \\
DenseComm$^\dagger$ & \tabmeanstd{77.48}{0.59} & \tabmeanstd{68.40}{2.01} & \tabmeanstd{60.77}{2.07} & \tabmeanstd{58.02}{0.69} & \tabmeanstd{83.65}{0.33} & \tabmeanstd{68.40}{0.39} & 69.45 & \negv{0.74} & 0.59 & 17,441.49 \\
Draft-KV$^\dagger$  & \tabmeanstd{72.23}{0.90} & \tabmeanstd{60.13}{1.04} & \tabmeanstd{48.58}{0.57} & \tabmeanstd{49.74}{1.08} & \tabmeanstd{84.30}{0.71} & \tabmeanstd{69.04}{0.34} & 64.00 & \negv{6.19} & 1.33 & 7,896.38 \\
\bottomrule
\end{tabular*}
\endgroup
\end{table}

%% file: table/private.tex
\begin{table}[t]
\centering
\caption{Performance comparison under private-evidence transfer using Qwen3-4B for all agents. Task scores report the mean and standard deviation over 3 runs. Avg, $\Delta$, Latency, and Payload report seed means. Single receives the full evidence and the query directly, while the communication methods split the evidence between two senders that cannot see the query. LatentMAS and KITE use 40 latent steps, KVComm uses a layer retention ratio of 0.5 (19 of 36 layers), and CacheBack selects 50\% of the tokens. Avg is the unweighted mean of the three F1 scores, and $\Delta$ is its difference from Single. Latency (GPU-seconds) and Payload (KiB) are averaged per example. Bold marks the best mean score among communication methods.}
\label{tab:information-qwen}

\begingroup
\renewcommand{\arraystretch}{1.15}
\setlength{\tabcolsep}{2pt}
\footnotesize
\newcommand{\tabmeanstd}[2]{#1\textsubscript{\tiny$\pm#2$}}
\newcommand{\pos}[1]{\textcolor{teal!85!black}{$+$#1}}
\newcommand{\negv}[1]{\textcolor{red!75!black}{$-$#1}}
\newcommand{\grp}[1]{\multicolumn{11}{@{}l}{\textit{#1}} \\[1pt]}

\begin{tabular*}{\textwidth}{@{\extracolsep{\fill}}lrrrrrrrrrr@{}}
\toprule
& \multicolumn{2}{c}{HotpotQA ($\uparrow$)} & \multicolumn{2}{c}{MuSiQue ($\uparrow$)} & \multicolumn{2}{c}{QASPER ($\uparrow$)} & \multicolumn{2}{c}{Average F1 ($\uparrow$)} & \multicolumn{2}{c}{Cost ($\downarrow$)} \\
\cmidrule(lr){2-3}\cmidrule(lr){4-5}\cmidrule(lr){6-7}\cmidrule(lr){8-9}\cmidrule(l){10-11}
Method & EM & F1 & EM & F1 & EM & F1 & Avg & $\Delta$ & Latency & Payload \\
\midrule
\grp{Full-context reference}
Single & \tabmeanstd{46.65}{0.06} & \tabmeanstd{62.16}{0.07} & \tabmeanstd{23.43}{0.10} & \tabmeanstd{30.85}{0.23} & \tabmeanstd{12.74}{0.14} & \tabmeanstd{33.27}{0.04} & 42.10 & -- & 1.25 & -- \\
\midrule
\grp{Two senders $\rightarrow$ receiver, text communication}
TextMAS & \textbf{\tabmeanstd{43.38}{0.21}} & \textbf{\tabmeanstd{58.84}{0.07}} & \textbf{\tabmeanstd{21.58}{0.31}} & \textbf{\tabmeanstd{28.40}{0.06}} & \tabmeanstd{12.04}{0.14} & \textbf{\tabmeanstd{33.97}{0.27}} & \textbf{40.40} & \negv{1.69} & 9.29 & 6.47 \\
\midrule
\grp{Two senders $\rightarrow$ receiver, latent communication}
LatentMAS & \tabmeanstd{16.03}{0.01} & \tabmeanstd{25.86}{0.19} & \tabmeanstd{5.23}{0.02} & \tabmeanstd{8.21}{0.03} & \tabmeanstd{10.25}{0.28} & \tabmeanstd{27.88}{0.14} & 20.65 & \negv{21.44} & 2.63 & 402,956.44 \\
KITE      & \tabmeanstd{4.77}{0.00} & \tabmeanstd{6.97}{0.00} & \tabmeanstd{1.45}{0.00} & \tabmeanstd{3.56}{0.00} & \textbf{\tabmeanstd{13.33}{0.00}} & \tabmeanstd{13.58}{0.00} & 8.03 & \negv{34.06} & 0.62 & 11,249.54 \\
KVComm    & \tabmeanstd{29.08}{0.04} & \tabmeanstd{39.01}{0.04} & \tabmeanstd{8.84}{0.08} & \tabmeanstd{12.83}{0.05} & \tabmeanstd{12.01}{0.09} & \tabmeanstd{25.58}{0.01} & 25.80 & \negv{16.29} & 0.87 & 202,301.80 \\
CacheBack & \tabmeanstd{32.33}{0.20} & \tabmeanstd{46.07}{0.16} & \tabmeanstd{12.87}{0.00} & \tabmeanstd{19.27}{0.21} & \tabmeanstd{9.12}{0.09} & \tabmeanstd{29.80}{0.42} & 31.71 & \negv{10.38} & 1.28 & 6,878.84 \\
\bottomrule
\end{tabular*}
\endgroup
\end{table}

%% file: sections/ablation.tex
\section{Mechanism Analysis}
\label{sec:diagnostics}

To explain why latent communication consistently underperforms single-model and text baselines in Section~\ref{sec:main-results}, we trace the lifecycle of a latent message across four diagnostic stages: $i)$ whether the receiver utilizes sample-specific message content (Section~\ref{sec:diag-intervention}); $ii)$ how inherited KV caches alter receiver attention (Section~\ref{sec:diag-attention}); $iii)$ how stable continuous recursion remains under numerical perturbations (Section~\ref{sec:diag-fragility}); and $iv)$ how effectively compressed channels filter supporting evidence from distractors (Section~\ref{sec:diag-budget}).
Unless otherwise specified, all analyses use seed 42 and the configurations from Section~\ref{sec:setup}.

\subsection{Do Receivers Use Message Content?}
\label{sec:diag-intervention}

Following causal mediation analysis~\citep{vig2020investigating,meng2022locating}, we apply counterfactual message interventions on a mixed set of 512 shared-input questions (256 ARC-C, 128 MATH-500, and 128 MMLU-Redux).
While holding the workflow, receiver question, and bridge parameters fixed, we replace the transmitted message with four counterfactuals: $i)$ \textit{Sample}, re-running evaluation with another random seed; $ii)$ \textit{Zero}, zeroing message tensors while retaining their slots and attention mask; $iii)$ \textit{Gaussian}, sampling per-layer, per-head, per-token Gaussian directions rescaled to match the original $L_2$ norm; and $iv)$ \textit{Swap}, substituting the message from another question in the same batch.
For LatentMAS and KITE, we intervene exclusively on the 120 latent KV positions of the three intermediate agents while preserving prompt caches; for learned interfaces, we replace sender features prior to the projection bridge.
Because C2C assumes identical sender and receiver contexts, we omit it from \textit{Swap}.

\begin{figure}[!htb]
    \centering
    \includegraphics[width=\linewidth]{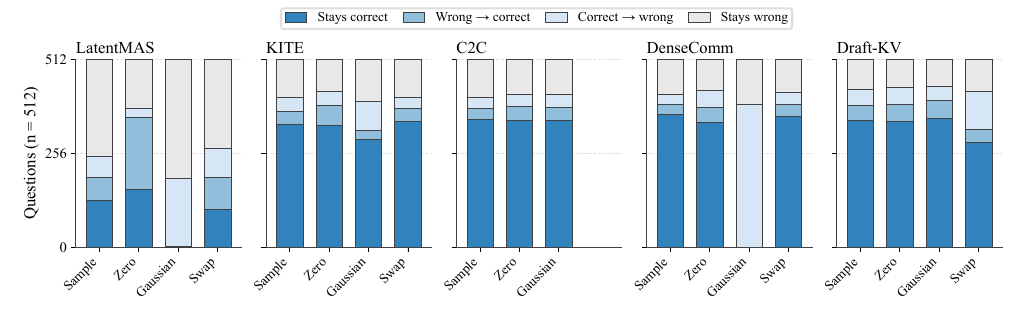}
    \caption{Answer flips under four counterfactual interventions on the 512-question mixed set relative to standard evaluation using Qwen3-1.7B.}
    \label{fig:flips}
\end{figure}

As shown in Figure~\ref{fig:flips}, resampling noise under \textit{Sample} already induces numerous answer flips across all methods, providing the baseline against which content sensitivity must be judged.
Relative to \textit{Sample}, no method other than Draft-KV reacts to \textit{Swap} beyond resampling noise, demonstrating that most receivers ignore sample-specific message content.
The remaining interventions clarify what drives receiver behavior: \textit{Zero} improves LatentMAS while \textit{Gaussian} collapses both LatentMAS and DenseComm, showing sensitivity to message presence and norm rather than semantics.
Conversely, Draft-KV remains invariant under \textit{Zero} and \textit{Gaussian} but degrades under \textit{Swap}, indicating that its receiver reads message content without converting matched messages into net accuracy gains over the standalone receiver.
In addition, we define the net change of each intervention as $\Delta_{\text{pp}} = (N_{\mathrm{w}\to\mathrm{c}} - N_{\mathrm{c}\to\mathrm{w}})/N \times 100$, where $N_{\mathrm{w}\to\mathrm{c}}$ and $N_{\mathrm{c}\to\mathrm{w}}$ count the answers that turn from wrong to correct and from correct to wrong relative to the unmodified message. $\Delta_{\text{pp}}$ thus equals the accuracy change in percentage points, with positive values indicating gains (see Figure~\ref{fig:main}c-1).

To quantify internal message utilization, we measure \textbf{injection strength} and \textbf{message specificity} across receiver layers.
At receiver layer $\ell$ and response position $t$, let $A_{\ell,t}(m)$ and $A_{\ell,t}(\varnothing)$ denote the attention sublayer outputs with message $m$ and without a message, holding layer inputs fixed at the matched forward pass.
Defining the message-induced shift $\Delta_{\ell,t}(m) = A_{\ell,t}(m) - A_{\ell,t}(\varnothing)$ and letting $m_1,\dots,m_K$ denote messages from $K$ other batch questions, we compute:
\[
\rho_\ell = \frac{\mathbb{E}_t\lVert\Delta_{\ell,t}(m)\rVert_2}{\mathbb{E}_t\lVert A_{\ell,t}(\varnothing)\rVert_2},
\qquad
S_\ell = 1 - \frac{1}{K}\sum_{j=1}^{K}\mathbb{E}_t\frac{\langle\Delta_{\ell,t}(m),\Delta_{\ell,t}(m_j)\rangle}{\lVert\Delta_{\ell,t}(m)\rVert_2\lVert\Delta_{\ell,t}(m_j)\rVert_2},
\]
where $\rho_\ell$ measures relative output perturbation magnitude and $S_\ell$ measures directional specificity ($S_\ell = 0$ indicates a content-independent shift, whereas $S_\ell \approx 1$ indicates orthogonal message-specific shifts), averaged over response positions and questions.

\begin{figure}[!htb]
    \centering
    \begin{subfigure}[b]{0.48\textwidth}
        \centering
        \includegraphics[width=\linewidth]{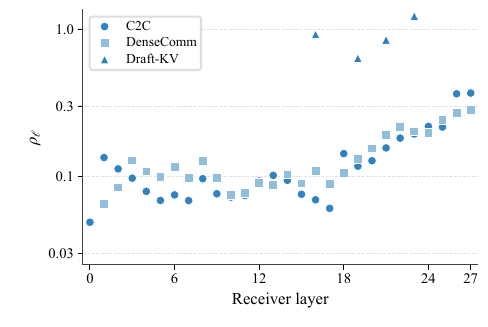}
        \caption{}
        \label{fig:rho}
    \end{subfigure}
    \hfill
    \begin{subfigure}[b]{0.48\textwidth}
        \centering
        \includegraphics[width=\linewidth]{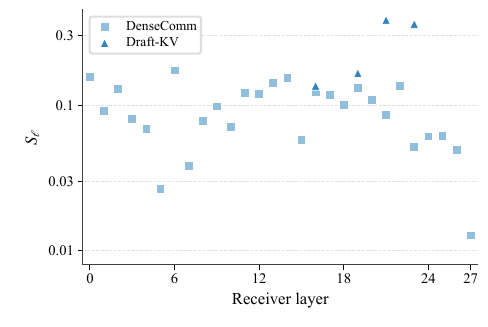}
        \caption{}
        \label{fig:s}
    \end{subfigure}
    \caption{Per-layer injection strength ($\rho_\ell$) and message specificity ($S_\ell$) of learned interfaces using Qwen3-1.7B. Draft-KV injects exclusively at receiver layers 16, 19, 21, and 23.}
\end{figure}

Figures~\ref{fig:rho} and~\ref{fig:s} corroborate the counterfactual flip patterns.
C2C and DenseComm inject weakly across early and middle layers ($\rho_\ell = 0.02$--$0.13$ in layers $0$--$17$), and DenseComm exhibits near-zero specificity throughout ($S_\ell = 0.01$--$0.17$), pushing receiver representations along a largely static, content-agnostic direction.
By contrast, Draft-KV injects strongly at its four target layers ($\rho_\ell = 0.64$--$1.22$) with substantially higher specificity in layers $21$--$23$ ($S_\ell = 0.36$--$0.38$), explaining why mismatched messages under \textit{Swap} severely perturb its predictions.

Crucially, since half of our intervention set is drawn from the in-distribution ARC-C pool, this lack of \textit{Swap} sensitivity and directional specificity persists even within the training distribution rather than arising solely from out-of-domain shift.
\subsection{Contextual Latent Contamination in KV Transfer}
\label{sec:diag-attention}

\begin{wrapfigure}{r}{.6\textwidth}
\centering
\includegraphics[width=\linewidth]{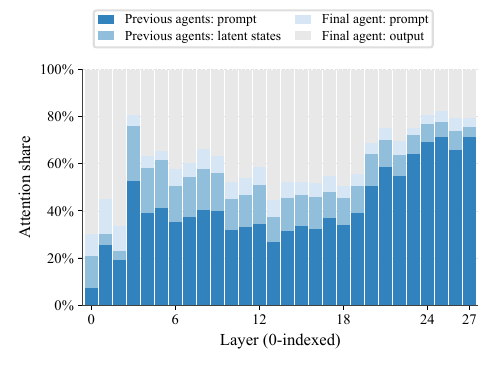}
\caption{Per-layer attention share of the final agent's generated tokens in the four-agent LatentMAS workflow using Qwen3-1.7B.}
\label{fig:attention_share}
\end{wrapfigure}

Since zeroing latent KV entries improves LatentMAS in Section~\ref{sec:diag-intervention}, the transmitted states actively harm rather than merely fail to assist the final agent.
To locate this interference, we record the per-layer attention mass of the final agent's output tokens on the same 512 questions across four context groups: previous agents' prompts, previous agents' latent states, the final agent's prompt, and the final agent's own generated prefix.
As shown in Figure~\ref{fig:attention_share}, previous latent states receive only 4\%--24\% of attention across layers, whereas previous agents' prompts dominate, absorbing 65\%--72\% in the deepest layers.
The layer-averaged attention mass is presented in Figure~\ref{fig:main}c-2.

\begin{table}[!htb]
    \centering
    \caption{LatentMAS accuracy (\%) on the 512-question mixed set under different masked-key conditions. Best results per column are in \textbf{bold}.}
    \label{tab:masked_keys}
    \small
    \setlength{\tabcolsep}{8pt}
    \renewcommand{\arraystretch}{1.18}
    \begin{tabular}{lccccc}
        \toprule
        \textbf{Masked keys} & \textbf{ARC-C} & \textbf{MATH-500} & \textbf{MMLU-Redux} & \textbf{Macro avg} & \textbf{$\Delta$ vs.\ none} \\
        \midrule
        \rowcolor{gray!10}
        None (baseline)        & 47.66          & 23.44          & 38.28          & 36.46          & -- \\
        \midrule
        Previous prompts       & 10.55          & 0.78           & 6.25           & 5.86           & \textcolor{red!70!black}{$-30.60$} \\
        Previous latent states & \textbf{83.98} & 60.94          & \textbf{71.09} & \textbf{72.01} & \textcolor{teal!75!black}{$\mathbf{+35.55}$} \\
        Both                   & 82.03          & \textbf{65.63} & 67.97          & 71.88          & \textcolor{teal!75!black}{$+35.42$} \\
        \bottomrule
    \end{tabular}
\end{table}

We next isolate causal contributions by masking the keys of \textit{Previous prompts}, \textit{Previous latent states}, or \textit{Both} during the final agent's generation.

As presented in Table~\ref{tab:masked_keys}, masking previous latent states alone nearly doubles macro-average accuracy, while masking \textit{Both} yields identical performance, confirming that inherited prompts add no useful signal beyond the final agent's own prompt.
Conversely, masking only previous prompts leaves the latent states exposed and collapses accuracy to 5.9\%.
This pattern is consistent with \textit{contextual contamination}: inherited prompts absorb attention as a buffer, and once removed, the final agent attends directly to the corrupted latent KV entries.

We verify whether appended latent states similarly degrade performance in CacheBack under private-evidence transfer by comparing its standard 40 latent steps per sender against a zero-step variant.
As shown in Table~\ref{tab:cacheback-latent}, removing latent steps improves both EM and F1 on every benchmark, lifting three-dataset average F1 by 6.53 points while reducing latency by 10.6\%--23.1\% and lowering payload.
Thus, across both shared-input and private-evidence settings, appended continuous reasoning states act as a source of interference rather than transferable knowledge.

\begin{table}[!htb]
\centering
\caption{Effect of latent reasoning steps in CacheBack under private-evidence transfer (Qwen3-4B, compression factor 2), keeping token selection and query feedback invariant. Results use a single evaluation seed (42), whereas Table~\ref{tab:information-qwen} reports three-seed means.}
\label{tab:cacheback-latent}
\begingroup
\renewcommand{\arraystretch}{1.2}
\setlength{\tabcolsep}{4pt}
\footnotesize
\begin{tabular*}{\textwidth}{@{\extracolsep{\fill}}lrrrrrrrrr@{}}
\toprule
& \multicolumn{3}{c}{HotpotQA} & \multicolumn{3}{c}{MuSiQue} & \multicolumn{3}{c}{QASPER} \\
\cmidrule(lr){2-4}\cmidrule(lr){5-7}\cmidrule(l){8-10}
Latent steps & EM / F1 & Latency & Payload & EM / F1 & Latency & Payload & EM / F1 & Latency & Payload \\
\midrule
40 (baseline) & 32.61 / 46.30 & 0.91 & 5,010.86 & 12.87 / 18.98 & 1.42 & 8,453.09 & 9.25 / 30.40 & 3.39 & 17,416.42 \\
0         & \textbf{39.93} / \textbf{54.39} & \textbf{0.70} & \textbf{4,805.50} & \textbf{18.78} / \textbf{25.74} & \textbf{1.27} & \textbf{8,234.34} & \textbf{14.03} / \textbf{35.12} & \textbf{2.82} & \textbf{16,776.29} \\
\bottomrule
\end{tabular*}
\endgroup
\end{table}

\subsection{Numerical Fragility of Latent Recursion}
\label{sec:diag-fragility}

In continuous recursion, each intermediate agent feeds its last-layer hidden state back as the next input embedding for $T=40$ steps (120 steps total).
To quantify numerical stability, we compare normalized last-layer hidden states of LatentMAS and KITE on 128 ARC-C questions under greedy decoding at batch sizes 1 and 8 via relative $L_2$ difference $\|h^{8}-h^{1}\|_2/\|h^{1}\|_2$ and cosine distance $1-\cos(h^{8},h^{1})$.
Passing a fixed 315-token prompt without recursion yields a baseline relative $L_2$ difference of only $0.014$ (cosine distance $1.1\times10^{-4}$).

\begin{figure}[ht]
    \centering
    \begin{subfigure}[b]{0.48\textwidth}
        \centering
        \includegraphics[width=\linewidth]{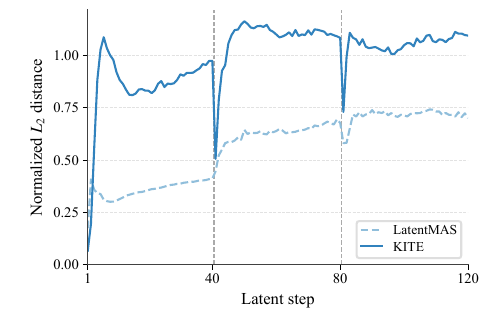}
        \caption{}
        \label{fig:batch_l2}
    \end{subfigure}
    \hfill
    \begin{subfigure}[b]{0.48\textwidth}
        \centering
        \includegraphics[width=\linewidth]{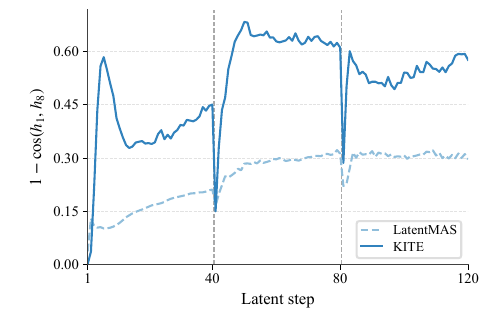}
        \caption{}
        \label{fig:batch_cosine}
    \end{subfigure}
    \caption{Batch sensitivity of latent recursion on 128 ARC-C questions. (a) Relative $L_2$ difference and (b) cosine distance between normalized last-layer hidden states at batch sizes 1 and 8 across latent steps.}
    \label{fig:fragility}
\end{figure}

As illustrated in Figure~\ref{fig:fragility}, continuous recursion amplifies batch-size perturbations far beyond single-pass noise, reaching mean relative $L_2$ differences of $0.566$ for LatentMAS ($40\times$ baseline) and $0.995$ for KITE ($70\times$ baseline).
KITE's divergence saturates near $1.0$ within five steps, and both methods dip only at steps 41 and 81 when subsequent agents re-anchor on discrete prompt tokens.
Because $T$ continuous steps through an $L$-layer transformer form a depth-$LT$ recurrence lacking discrete $\arg\max$ anchoring, minor floating-point reduction differences~\citep{yuan2025understanding} compound across steps, injecting non-reproducible noise into the transmitted states.

\begin{figure}[t]
\centering
\begin{subfigure}[b]{0.325\textwidth}
    \centering
    \includegraphics[width=\linewidth]{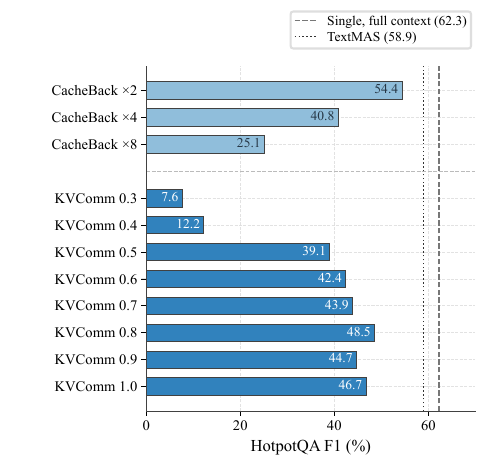}
    \caption{}
    \label{fig:accuracy_budgets}
\end{subfigure}
\hfill
\begin{subfigure}[b]{0.325\textwidth}
    \centering
    \includegraphics[width=\linewidth]{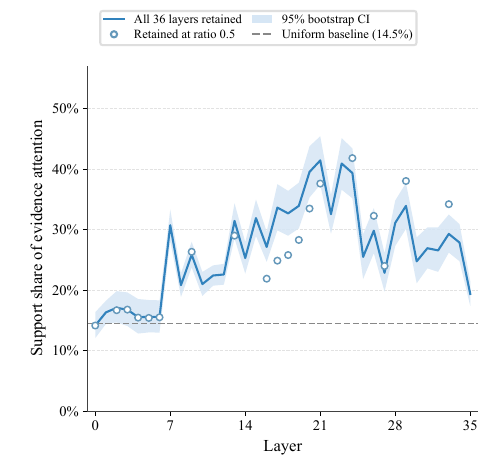}
    \caption{}
    \label{fig:kvcomm_evidence_attention}
\end{subfigure}
\hfill
\begin{subfigure}[b]{0.325\textwidth}
    \centering
    \includegraphics[width=\linewidth]{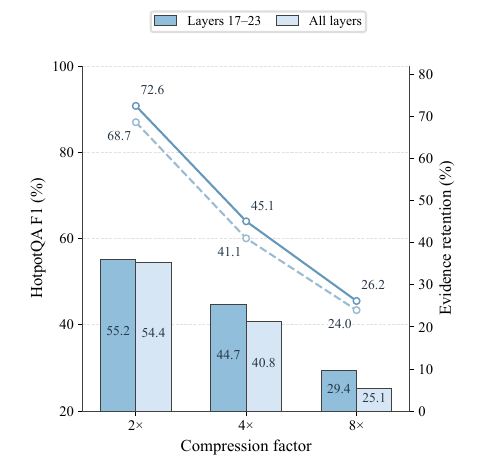}
    \caption{}
    \label{fig:cacheback_layers}
\end{subfigure}
\caption{Evidence filtering on the full HotpotQA development set (7,405 questions). (a) F1 (\%) across compression settings for CacheBack (0 latent steps, $2\times$--$8\times$) and KVComm (layer retention ratios $0.3$--$1.0$), compared with TextMAS and full-context Single. (b) Per-layer share of receiver question-token attention falling on supporting-document tokens in KVComm calculated using 32 randomly selected questions. (c) F1 and supporting-evidence retention of CacheBack ($2\times$--$8\times$) comparing all-layer scoring against middle layers 17--23.}
\label{fig:budget}
\end{figure}

\subsection{Evidence Filtering under a Payload Budget}
\label{sec:diag-budget}

In private-evidence transfer, senders process long contexts mixing supporting facts with distractors, requiring the channel to preserve signal under strict compression budgets.
Treating supporting-fact documents in the full HotpotQA development set (7,405 questions) as signal and remaining documents as distractors, we evaluate KVComm (layer ratios $0.3$--$1.0$) and CacheBack without latent steps ($2\times$--$8\times$, isolating token selection from the latent-step interference identified in Section~\ref{sec:diag-attention}).

As shown in Figure~\ref{fig:budget}(a), CacheBack F1 drops from 54.4\% ($2\times$) to 25.1\% ($8\times$) and KVComm peaks at 48.5\% (ratio 0.8), leaving both well below TextMAS (58.9\%) and full-context Single (62.3\%).
Figure~\ref{fig:budget}(b) explains why depth-wise pruning lags behind token selection: the share of receiver question-token attention on supporting evidence hovers near the 14.5\% uniform baseline in early layers before peaking at 32.5\%--41.4\% in middle layers $17$--$23$.
At ratio 0.5, KVComm retains unselective early layers while discarding selective middle layers, and every retained layer still transmits all distractor tokens, leaving roughly three-quarters of receiver context attention on distractors.

Guided by this layer profile, we restrict CacheBack's token-scoring calculation from all layers to middle layers $17$--$23$.
As presented in Figure~\ref{fig:budget}(c), layer-targeted scoring consistently raises both evidence retention and F1 across every compression factor, delivering gains of $+3.9$ and $+4.3$ F1 at $4\times$ and $8\times$.
Therefore, query-conditioned token filtering—particularly when scored at evidence-selective middle layers—is substantially more effective than layer-wise pruning for raising the signal-to-noise ratio of latent payloads. 

However, with distractors constituting 84\% of all documents, only 23.1\% of the tokens forwarded to the receiver stem from supporting evidence even after CacheBack ($2\times$) filtering (Figure~\ref{fig:main}c-4), underscoring the vulnerability of attention-based filtering under heavy distraction.

%% file: sections/discussion.tex
\section{Discussion}
\label{sec:discussion}

\subsection{Design and Evaluation Principles for Latent Communication}
\label{sec:implications}

The empirical shortfalls and mechanistic failures uncovered in Sections~\ref{sec:main-results} and~\ref{sec:diagnostics} establish four concrete criteria for evaluating and designing future latent communication protocols.

\textbf{Tasks Requiring Genuine Collaboration.}
On standard shared-input tasks, multi-agent text collaboration yields little or no gain over a strong single model: four-agent TextMAS trails Single (1.7B) (67.85 versus 70.20), two-agent TextMAS falls slightly below the 4B sender (81.27 versus 82.11), and full-context Single outperforms all multi-agent methods under private evidence, consistent with prior analyses of text-based MAS~\citep{wang2024rethinking,cemri2026multi}.
Fairly demonstrating the value of latent channels therefore requires regimes where collaboration itself provides structural leverage, such as complementary private evidence, heterogeneous model capabilities, or long-horizon workflows where token decoding becomes the dominant bottleneck.


\textbf{Causal Verification of Transmitted Content.}
Aggregate accuracy cannot verify whether a receiver utilizes sample-specific messages.
As demonstrated in Section~\ref{sec:diag-intervention}, cross-question swaps fall within resampling noise for every evaluated method except Draft-KV, while C2C and DenseComm exhibit weak injection strength in early and middle layers, while DenseComm additionally exhibits low directional specificity.
Counterfactual interventions (\textit{Zero}, norm-matched noise, and \textit{Swap}) should therefore accompany accuracy reports to verify causal content usage.

\textbf{Reconsidering Unsupervised Latent Reasoning and Precision Sensitivity.}
Existing experiments demonstrate that in training-free methods, latent reasoning steps lacking supervision signals substantially degrade task performance.
In LatentMAS, retaining prior prompts while masking out preceding latent steps nearly doubles macro-average accuracy from 36.5\% to 72.0\% (Section~\ref{sec:diag-attention}); similarly, removing 40 latent reasoning steps in CacheBack improves average F1 from 31.89 to 38.42.
Moreover, latent recursion exhibits pronounced sensitivity to numerical precision during batched inference (Section~\ref{sec:diag-fragility}).
Future latent communication schemes should therefore exercise caution before incorporating latent reasoning, as unguided continuous steps otherwise prove counterproductive.

\textbf{From Fixed-Ratio Filtering to Dynamic Evidence Gating.}
In private-evidence transfer, empirical results indicate that query-attention-based token selection yields tangible gains and achieves higher efficiency than depth-wise KV cache pruning.
Nevertheless, under distractor-heavy conditions, the signal-to-noise ratio remains low (Section~\ref{sec:diag-budget}), requiring 4,805.50 KiB per HotpotQA example compared to 5.22 KiB for condensed text reports in the HotpotQA diagnostic evaluation.
Future latent communication schemes should therefore move beyond fixed-ratio filtering and explore dynamic gating mechanisms to adaptively regulate evidence transfer.

\subsection{Limitations}
\label{sec:limitations}

Our main experiments use Qwen3 backbones at 1.7B and 4B scales, supplemented by Llama-3.2-1B-Instruct and cross-family shared-input experiments in Appendix~\ref{sec:additional_experiments}; larger model scales and cross-family private-evidence transfer remain untested.
Main results report means and standard deviations across three evaluation seeds, but do not quantify variance across independent training runs of the learned communication modules.
For learned interfaces, task-specific training uses a unified ARC pool, placing math and code evaluation in an out-of-distribution regime relative to the the ARC task-training data, although our results on in-distribution ARC-C already reveal similar performance shortfalls and content insensitivity.
Additionally, we adopt recommended method hyperparameters without exhaustive grid searches, and latency and payload reflect in-process HuggingFace execution on A100 GPUs using raw BF16 tensors; while serving optimizations or cache quantization~\citep{liu2024cachegen} can reduce absolute costs, they will not bridge a two- to five-order-of-magnitude payload gap over text.

\section{Conclusion}
\label{sec:conclusion}

In this paper, we present LatentCommBench, a unified evaluation benchmark and diagnostic suite covering seven representative latent communication methods across shared-input collaboration and private-evidence transfer.
Under consistent decoding, cost accounting, and single-model and text anchors, current latent channels trail both standalone models and identical-agent text workflows, driven by content-insensitive receivers, contextual KV contamination, numerical fragility in continuous recursion, and low evidence signal-to-noise ratios.

\textbf{Future work.}
Currently, standard shared-input benchmarks limit the observable advantage of multi-agent collaboration over single-model inference, and our cross-family evaluation remains limited.
We plan to address this gap by constructing genuinely collaborative benchmarks with heterogeneous agents and long-horizon workflows, alongside expanding LatentCommBench to additional model families, cross-family pairs, and serving-level cost profiling.
In addition, we will further explore query-conditioned, content-verified latent interfaces and study the conditions under which continuous states transmit more task-relevant information per byte than natural language.

%% file: sections/appendix.tex
\section{Benchmark Details}
\label{sec:benchmark-details}

LatentCommBench spans six shared-input benchmarks and three private-evidence benchmarks (Table~\ref{tab:appendix-datasets}).
The shared-input Avg reports the unweighted mean across the six task scores, and the private-evidence Avg reports the unweighted mean across the three F1 scores.

\begin{table}[!htb]
\centering
\caption{Statistics of the evaluation benchmarks. Examples count the scored questions or programming problems rather than documents, and HumanEval+ and MBPP+ use the extended EvalPlus tests.}
\label{tab:appendix-datasets}
\begingroup
\renewcommand{\arraystretch}{1.15}
\footnotesize
\newcommand{\grp}[1]{\multicolumn{4}{@{}l}{\textit{#1}} \\[1pt]}
\begin{tabular*}{\textwidth}{@{\extracolsep{\fill}}llrl@{}}
\toprule
Benchmark & Split or release & Examples & Metric \\
\midrule
\grp{Shared-input collaboration}
GSM8K & Main, test & 1,319 & Numeric-answer accuracy \\
MATH-500 & Test & 500 & Mathematical-answer accuracy \\
HumanEval+ & EvalPlus v0.1.10 & 164 & pass@1 \\
MBPP+ & EvalPlus v0.2.0 & 378 & pass@1 \\
ARC-C & Test & 1,172 & Option accuracy \\
MMLU-Redux & Redux 2.0, corrected test & 5,659 & Option accuracy \\
\midrule
\grp{Private-evidence transfer}
HotpotQA & Distractor, validation & 7,405 & EM / F1 \\
MuSiQue & v1.0, answerable development & 2,417 & EM / F1 \\
QASPER & v0.3, development & 1,005 & EM / F1 \\
\bottomrule
\end{tabular*}
\endgroup
\end{table}

\paragraph{Sources and Splits.}
For shared-input collaboration, we use the main configuration of GSM8K, the HuggingFaceH4 release of MATH-500, the AllenAI release of ARC-Challenge (ARC-C), and the Edinburgh release of MMLU-Redux 2.0, while HumanEval+ and MBPP+ draw problems and extended tests from their corresponding EvalPlus releases.
For private-evidence transfer, we use the distractor release of HotpotQA, MuSiQue v1.0, and QASPER v0.3, evaluating on their official validation or development splits.

\paragraph{Preprocessing.}
On MMLU-Redux, we apply the supplied label corrections and exclude items marked as having no valid answer or missing a required correction.
On ARC-C, we normalize option labels to consecutive letters without altering either the option order or the correct option.

\paragraph{Answer Parsing and Scoring.}
All scores are computed strictly from generated text or code, and unparseable predictions receive zero credit.
GSM8K prompts require a final \texttt{\#\#\# <final numeric answer>} line for numeric comparison against the reference answer, whereas MATH-500 prompts require a \verb|\boxed{...}| expression evaluated via symbolic parsing and equivalence verification.
For multiple-choice tasks, ARC-C requires a boxed option letter and MMLU-Redux requires \texttt{Answer: <letter>}; our option parser prioritizes explicit final-answer statements, accepts formatted letters or unambiguous option text, and ignores incidental letters inside reasoning traces.
For Draft-KV, option accuracy is likewise computed from generated text rather than classification logits, even though its task stage uses an option-classification objective (Appendix~\ref{sec:training-details}).
On HumanEval+ and MBPP+, prompts request a complete Python function with required signatures and imports, and each extracted program is executed against the extended tests.
With one candidate per problem, pass@1 equals the fraction of problems passing all required tests, and neither reference solutions nor hidden tests appear in agent inputs.

For private-evidence transfer, the final answer is extracted from the last explicit \texttt{Answer:} line when present.
EM and F1 apply standard text normalization (lowercasing, punctuation and article removal, and whitespace normalization), with F1 computed from multiset token overlap and both metrics taking the maximum over valid reference answers.
HotpotQA additionally enforces its special-answer mismatch rule for \texttt{yes}, \texttt{no}, and \texttt{noanswer}, MuSiQue includes answer aliases, and QASPER references cover free-form answers, comma-joined extractive spans, boolean answers, and \texttt{Unanswerable}.
Across all three benchmarks, evaluation scores answer content only, without supporting-fact prediction.

\paragraph{Evidence Allocation.}
Given an ordered evidence list $\mathcal{D}=(d_1,\ldots,d_n)$, sender $S_1$ receives the first $\lfloor n/2\rfloor$ documents and sender $S_2$ receives the remainder, yielding partitions that differ by at most one document.
HotpotQA and MuSiQue retain all distractor documents, whereas QASPER treats the abstract and each body section as individual evidence units.
The receiver observes only the question, whereas the full-context Single reference observes the question together with the complete evidence list $\mathcal{D}$.

\begin{table*}[!ht]
\centering
\caption{
Distribution of private documents between the two senders.
Token counts include document titles and contents tokenized with the Qwen3-4B tokenizer, excluding prompts and chat-template tokens.
Supporting documents are identified using the official supporting-fact annotations for HotpotQA, the \texttt{is\_supporting} labels for MuSiQue, and human-annotated evidence spans mapped to paper sections for QASPER.
}
\label{tab:private-evidence-distribution}

\begingroup
\renewcommand{\arraystretch}{1.12}
\setlength{\tabcolsep}{5pt}
\small

\begin{tabular*}{\textwidth}{
    @{\extracolsep{\fill}}
    l
    rr
    rr
    rr
    @{}
}
\toprule
& \multicolumn{2}{c}{HotpotQA}
& \multicolumn{2}{c}{MuSiQue}
& \multicolumn{2}{c}{QASPER} \\
\cmidrule(lr){2-3}
\cmidrule(lr){4-5}
\cmidrule(lr){6-7}
Distribution category
& Sender 1 & Sender 2
& Sender 1 & Sender 2
& Sender 1 & Sender 2 \\
\midrule
All documents
& 36,841 & 36,859
& 24,152 & 24,163
& 7,067 & 7,562 \\

All document tokens
& 5,090,250 & 5,111,675
& 3,017,451 & 3,030,528
& 2,604,980 & 2,408,488 \\

Supporting documents
& 7,327 & 7,483
& 3,178 & 3,226
& 642 & 624 \\

Supporting-evidence tokens
& 803,911 & 830,665
& 426,109 & 440,882
& 317,231 & 313,168 \\

Distractor documents
& 29,514 & 29,376
& 20,974 & 20,937
& 6,425 & 6,938 \\

Distractor tokens
& 4,286,339 & 4,281,010
& 2,591,342 & 2,589,646
& 2,287,749 & 2,095,320 \\
\bottomrule
\end{tabular*}
\endgroup
\end{table*}

\section{Method Implementation Details}
\label{sec:method-details}

\paragraph{Execution and Decoding Specifics.}
Main evaluations use three seeds (42, 0, and 1), and agents sharing a backbone share frozen weights while maintaining separate inference states.
Although the target batch size is 32 per worker, trailing partial batches, early sequence completion, and memory-driven batch splitting can reduce the effective batch size during inference.
Within two-agent shared-input workflows, sender drafts for both Draft-KV and two-agent TextMAS are decoded greedily under their 512-token budget, whereas receivers retain the shared-input sampling configuration.
In Draft-KV, pre-RoPE K/V states at draft positions are captured and routed into the receiver's gated side-attention branch.

\paragraph{Multi-Agent Cache and Fan-In Handling.}
In four-agent shared-input workflows, LatentMAS and KITE run 40 latent steps per intermediate agent, totaling 120 latent steps before the responder decodes the final answer.
In private-evidence fan-in, LatentMAS and KITE concatenate the two sender caches in sender order.
For KVComm's unselected layers, the receiver retains only a single first-valid-token attention sink from the first sender and drops the second sender's cache.

\paragraph{Layer Calibration (KITE and KVComm).}
KITE calibrates its communication layers without reference answers via teacher-forced hidden-state reconstruction over up to 128 tokens at batch size 4, and holds the resulting layers fixed across all benchmarks without test-set tuning.
KVComm calibrates per benchmark on one unlabeled evaluation input sampled with seed 42, which remains in the evaluated split because calibration uses no labels.
Under retention ratio $r=0.5$, KVComm keeps 19 of 36 layers on Qwen3-4B (layer 0 alongside the top-ranked layers) while preserving its native sparse attention mask and positional handling.

\paragraph{CacheBack Selection and Payload Accounting.}
Each sender encodes its evidence partition and executes $T=40$ latent steps query-agnostically before receiver query feedback scores candidate source positions.
For a source prompt of length $L$ (including chat-template tokens) and compression factor $c$, the retained token budget is given as follows:
\begin{equation}
B=\left\lceil\frac{L+T}{c}\right\rceil.
\end{equation}
The transmitted representations are selected tokens' input embeddings and last-layer hidden states from latent reasoning. After norm alignment, these representations are concatenated and passed to the receiver as \texttt{inputs\_embeds} for re-encoding. Because this interface does not inject sender KV caches, CacheBack pairs query-agnostic encoding with query-dependent selection, and both the query feedback and selected vectors count toward total payload.

\section{Training Details}
\label{sec:training-details}

For C2C, DenseComm, and Draft-KV, we freeze both sender and receiver backbones and optimize only the method-specific communication modules.
Each method retains its native general-corpus objectives and stage ordering, adapted to our Qwen3 backbones, unified ARC task pool, and training budgets (Table~\ref{tab:appendix-training}).

\subsection{Training Data}

\paragraph{ARC Task Pool.}
The shared task pool merges the training and validation splits of ARC-Easy (2,251 and 570 examples) and ARC-Challenge (1,119 and 299 examples).
Stratifying by ARC subset and original split with seed 31,847 yields 3,602 training examples and 637 validation examples.

\paragraph{OpenHermes-2.5 Data.}
For C2C \textit{fuser training}, we filter the first 500,000 OpenHermes-2.5 conversations under a 2,048-token sequence limit using the shared Qwen3 tokenizer, retaining 493,818 training and 4,989 validation examples supervised on the reference assistant reply.
For DenseComm \textit{Phase I}, we take 500,000 training and 128 validation conversation histories ending prior to the final assistant reply, training the transformed sender cache to reconstruct the receiver's native K/V representations of the same history without assistant-reply generation targets.
Draft-KV draws two disjoint subsets from the first 500,000 records: a \textit{reconstruction} set of deduplicated reference assistant messages (16--128 tokens; 4,096 training and 512 gate-validation examples) paired with a fixed exact-reconstruction instruction, and a disjoint \textit{answer-alignment} set (reference replies of 16--256 tokens; 8,192 training and 512 gate-validation examples) pairing each input with an EOS-terminated sender draft of up to 512 tokens without correctness filtering.

\paragraph{ARC Supervision.}
DenseComm Phase II and C2C ARC adaptation share identical offline receiver-generated targets.
During offline construction, Qwen3-1.7B observes the question, options, and ground-truth option and decodes greedily in non-thinking mode for up to 1,136 tokens; discarding incorrect, unparseable, malformed, or truncated outputs leaves 3,376 training and 597 validation trajectories ending in a normalized \verb|\boxed{letter}| answer.

Following the official implementation, Draft-KV instead retains all 3,602 training and 637 validation ARC examples, generating unfiltered Qwen3-4B drafts (up to 512 tokens) from the question and options alone.
The receiver is trained with cross-entropy over the correct option and evaluated via free-form generation parsed by the unified task parser.

\subsection{Optimization}

\begin{table}[!htb]
\centering
\caption{Training budgets of the communication modules. Batch size is the effective batch size per optimizer update, and update counts include reconstruction replay where applicable. For Draft-KV, the two learning rates correspond to projection and gate parameters.}
\label{tab:appendix-training}
\begingroup
\renewcommand{\arraystretch}{1.15}
\footnotesize
\begin{tabular*}{\textwidth}{@{\extracolsep{\fill}}llrrr@{}}
\toprule
Method & Stage & Updates & Batch size & Learning rate \\
\midrule
C2C & Fuser training & 7,716 & 64 & $10^{-4}$ \\
C2C & ARC adaptation & 844 & 16 & $10^{-4}$ \\
\midrule
DenseComm & Phase I & 30,000 & 32 & $10^{-3}$ \\
DenseComm & Phase II & 844 & 16 & $10^{-4}$ \\
\midrule
Draft-KV & Reconstruction & 16,000 & 64 & $10^{-3}/10^{-2}$ \\
Draft-KV & Answer alignment & 4,000 & 32 & $2\!\times\!10^{-4}/10^{-3}$ \\
Draft-KV & Task training & 5,000 & 16 & $10^{-4}/5\!\times\!10^{-4}$ \\
\bottomrule
\end{tabular*}
\endgroup
\end{table}

All stages optimize only trainable communication parameters using AdamW and gradient-norm clipping at 1.0 (Table~\ref{tab:appendix-training}).

\paragraph{C2C.}
C2C trains 529,228,280 parameters across three-layer fusers (hidden and intermediate widths 1,024, dropout 0.1) with weight decay 0.01, linear decay with 10\% warmup, and seed 42.
Fuser training runs for one epoch under a 2,048-token limit while annealing gate temperature from 1.0 to 0.001.
ARC adaptation runs for four epochs at fixed temperature 0.001 under input, target, and total sequence caps of 2,048, 1,152, and 3,216 tokens, selecting checkpoints by validation loss.

\paragraph{DenseComm.}
DenseComm trains 235,856,096 parameters in per-KV-group transformations (expansion factor 16) using weight decay 0.01, linear schedules with 1,000 and 61 warmup updates for Phases I and II, and seed 42.
Phase I minimizes squared K/V reconstruction error under a 2,048-token limit.
Initialized from the final Phase I checkpoint, Phase II trains for four epochs over accepted receiver trajectories (2,048-token input and 1,152-token target caps), sampling context-aware and context-unaware receiver prompts with equal probability and evaluating the final checkpoint with the context-aware prompt.

\paragraph{Draft-KV.}
Connecting the four layer pairs specified in Section~\ref{sec:setup}, Draft-KV trains 8,388,640 parameters in bias-free K/V projections and per-head gates using constant learning rates without warmup or weight decay.
Answer alignment initializes from the reconstruction checkpoint selected by the NLL gap between zeroed and matched messages, alternating four causal answer-NLL updates with one reconstruction-replay update (3,200 and 800 updates, respectively) and selecting checkpoints by the causal NLL gap subject to reconstruction preservation.
Following the native stage transition, task training initializes from the \emph{final} answer-alignment checkpoint and alternates four ARC updates with one OpenHermes reconstruction-replay update (4,000 and 1,000 updates, respectively).
Letting $\ell_{\mathrm{m}}$, $\ell_{\mathrm{d}}$, and $\ell_0$ denote the correct-option NLL under matched, deranged (swapped), and absent messages, the task objective is defined as follows:
\begin{equation}
\mathcal{L}_{\mathrm{task}}=\ell_{\mathrm{m}}+0.1\max\{0,\ell_{\mathrm{d}}-\operatorname{sg}(\ell_0)-0.1\},
\end{equation}
where $\operatorname{sg}(\cdot)$ denotes stop-gradient, so the penalty activates only when a mismatched draft worsens NLL relative to the no-message baseline by more than 0.1.

\newpage
\section{Additional Experiments}
\label{sec:additional_experiments}
Table~\ref{tab:reasoning-heterogeneous} examines whether the trends in the main shared-input results persist across model families. We include homogeneous Llama-3.2-1B-Instruct and Qwen3-4B four-agent controls alongside a heterogeneous workflow in which a Qwen3-4B sender communicates with a Llama-3.2-1B-Instruct receiver. The qualitative picture is consistent with the main results: natural-language communication provides the strongest heterogeneous accuracy while using a small payload, whereas the trained continuous-message methods improve only modestly over the Llama receiver and remain substantially behind the text baseline. The homogeneous 4B results likewise show that TextMAS and KITE remain close to the corresponding single-model reference, while LatentMAS incurs a larger accuracy drop and a much higher communication cost. Thus, changing the receiver architecture does not materially alter the accuracy--communication trade-offs observed in Table~\ref{tab:reasoning-qwen}.
\begin{table}[ht]
\centering
\caption{Performance comparison under shared-input collaboration with homogeneous and heterogeneous backbones. The Llama-only and heterogeneous workflows are compared with the Llama-3.2-1B-Instruct Single reference, whereas the four-agent 4B workflow is compared with Single (4B). The heterogeneous two-agent workflow uses Qwen3-4B as the sender and Llama-3.2-1B-Instruct as the receiver. $^\dagger$ marks methods with trained communication modules (frozen backbones). Avg is the unweighted mean of the six task scores, and $\Delta$ is its difference from the corresponding Single reference. Latency (GPU-seconds) and Payload (KiB) are averaged per example. Bold marks the best score among communication methods within each workflow.}
\label{tab:reasoning-heterogeneous}

\begingroup
\renewcommand{\arraystretch}{1.15}
\setlength{\tabcolsep}{3pt}
\footnotesize
\newcommand{\pos}[1]{\textcolor{teal!85!black}{$+$#1}}
\newcommand{\negv}[1]{\textcolor{red!75!black}{$-$#1}}
\newcommand{\grp}[1]{\multicolumn{11}{@{}l}{\textit{#1}} \\[1pt]}

\begin{tabular*}{\textwidth}{@{\extracolsep{\fill}}lcccccccrrr@{}}
\toprule
& \multicolumn{6}{c}{Task performance ($\uparrow$)} & \multicolumn{2}{c}{Average ($\uparrow$)} & \multicolumn{2}{c}{Cost ($\downarrow$)} \\
\cmidrule(lr){2-7}\cmidrule(lr){8-9}\cmidrule(l){10-11}
Method & GSM8K & MATH-500 & HumanEval+ & MBPP+ & ARC-C & MMLU-Redux & Avg & $\Delta$ & Latency & Payload \\
\midrule
\grp{Single-model references}
Single & 48.82 & 25.40 & 14.63 & 29.89 & 44.28 & 44.39 & 34.57 & -- & 0.31 & -- \\
Single (4B)   & 91.28 & 81.73 & 79.88 & 67.37 & 92.49 & 79.90 & 82.11 & -- & 1.07 & -- \\
\midrule
\grp{Four-agent sequential workflow (Llama-3.2-1B-Instruct)}
TextMAS   & \textbf{23.81} & \textbf{20.20} & 9.15 & 7.14 & \textbf{35.67} & \textbf{34.16} & \textbf{21.69} & \negv{12.88} & 5.59 & 16.66 \\
LatentMAS & 4.93 & 2.80 & 1.83 & 1.32 & 3.84 & 2.76 & 2.91 & \negv{31.66} & 1.26 & 40,841.46 \\
KITE      & 21.08 & 10.20 & \textbf{12.80} & \textbf{9.26} & 29.69 & 28.68 & 18.62 & \negv{15.95} & 0.69 & 2,553.76 \\

\midrule

\grp{Four-agent sequential workflow (4B)}
TextMAS   & \textbf{90.60} & \textbf{82.20} & \textbf{76.22} & 56.61 & \textbf{92.41} & \textbf{78.53} & 79.43 & \negv{2.68} & 9.00 & 12.10 \\
LatentMAS & 53.53 & 53.20 & 62.80 & 58.99 & 86.60 & 64.53 & 63.28 & \negv{18.83} & 2.07 & 165,610.90 \\
KITE      & 89.76 & 80.20 & 75.00 & \textbf{65.87} & 91.89 & 78.23 & \textbf{80.16} & \negv{1.95} & 1.01 & 4,601.39 \\
\midrule
\grp{Two-agent workflow (Qwen3-4B $\rightarrow$ Llama-3.2-1B-Instruct)}
TextMAS             & \textbf{81.58} & \textbf{55.60} & \textbf{54.88} & \textbf{47.88} & \textbf{84.22} & \textbf{72.49} & \textbf{66.11} & \pos{31.54} & 0.95 & 1.37 \\
C2C$^\dagger$       & 46.70 & 27.80 & 29.27 & 25.93 & 54.10 & 41.00 & 37.46 & \pos{2.89} & 0.77 & 6,898.83 \\
DenseComm$^\dagger$ & 46.78 & 27.00 & 35.37 & 39.15 & 60.32 & 46.12 & 42.46 & \pos{7.89} & 0.39 & 17,959.34 \\
Draft-KV$^\dagger$  & 47.31 & 21.80 & 22.56 & 37.83 & 37.97 & 44.34 & 35.30 & \pos{0.73} & 0.99 & 7,927.96 \\
\bottomrule
\end{tabular*}
\endgroup
\end{table}

\newpage

\section{Details of the Mechanism Analyses}
\label{sec:app-mechanism}

\subsection{Causal Message Interventions}
Tables~\ref{tab:causal-accuracy-latent}--\ref{tab:causal-accuracy-draftkv} report the per-dataset results underlying the causal intervention analysis. Table~\ref{tab:causal-accuracy-latent} covers LatentMAS and KITE, Table~\ref{tab:causal-accuracy-interfaces} covers C2C and DenseComm, and Table~\ref{tab:causal-accuracy-draftkv} covers Draft-KV. For each intervention $X$, $\Delta$ is the accuracy difference from the matched condition, C$\rightarrow$W counts examples that are correct under matched and wrong under $X$, and W$\rightarrow$C counts the reverse transition. Sample leaves the message unchanged and changes only the decoding seed. Zero replaces the transmitted message with zeros while preserving its slots and masks. Gaussian preserves each message vector's norm while replacing its direction with an isotropic Gaussian direction. Swap substitutes a valid message from another example; for C2C, this substitution is applied after token and layer alignment and before projection and fusion.

\begin{table}[!htb]
\centering
\caption{Causal interventions for the training-free latent methods. Accuracy and $\Delta$ are reported in percent and percentage points; transitions are measured relative to Matched.}
\label{tab:causal-accuracy-latent}
\begingroup
\setlength{\tabcolsep}{6pt}
\scriptsize
\renewcommand{\arraystretch}{0.96}
\begin{tabular}{llrrrr}
\toprule
Dataset & Condition & Accuracy (\%) & $\Delta$ (pp) & C$\rightarrow$W & W$\rightarrow$C \\
\midrule
\multicolumn{6}{l}{\textit{LatentMAS}} \\
ARC-C & Matched & 48.05 & -- & -- & -- \\
 & Sample & 49.61 & +1.56 & 28 & 32 \\
 & Zero & 77.34 & +29.30 & 16 & 91 \\
 & Gaussian & 0.00 & -48.05 & 123 & 0 \\
 & Swap & 48.44 & +0.39 & 44 & 45 \\
\addlinespace[1pt]
MATH-500 & Matched & 17.97 & -- & -- & -- \\
 & Sample & 21.09 & +3.13 & 13 & 17 \\
 & Zero & 58.59 & +40.63 & 3 & 55 \\
 & Gaussian & 3.13 & -14.84 & 23 & 4 \\
 & Swap & 24.22 & +6.25 & 13 & 21 \\
\addlinespace[1pt]
MMLU-Redux & Matched & 30.47 & -- & -- & -- \\
 & Sample & 29.69 & -0.78 & 15 & 14 \\
 & Zero & 62.50 & +32.03 & 8 & 49 \\
 & Gaussian & 0.00 & -30.47 & 39 & 0 \\
 & Swap & 27.34 & -3.13 & 23 & 19 \\
\midrule
\multicolumn{6}{l}{\textit{KITE}} \\
ARC-C & Matched & 82.42 & -- & -- & -- \\
 & Sample & 81.64 & -0.78 & 16 & 14 \\
 & Zero & 83.98 & +1.56 & 18 & 22 \\
 & Gaussian & 75.39 & -7.03 & 24 & 6 \\
 & Swap & 83.59 & +1.17 & 11 & 14 \\
\addlinespace[1pt]
MATH-500 & Matched & 61.72 & -- & -- & -- \\
 & Sample & 58.59 & -3.13 & 12 & 8 \\
 & Zero & 65.63 & +3.91 & 8 & 13 \\
 & Gaussian & 41.41 & -20.31 & 31 & 5 \\
 & Swap & 61.72 & +0.00 & 8 & 8 \\
\addlinespace[1pt]
MMLU-Redux & Matched & 64.06 & -- & -- & -- \\
 & Sample & 67.97 & +3.91 & 10 & 15 \\
 & Zero & 67.97 & +3.91 & 13 & 18 \\
 & Gaussian & 57.81 & -6.25 & 22 & 14 \\
 & Swap & 67.19 & +3.13 & 11 & 15 \\
\bottomrule
\end{tabular}
\endgroup
\end{table}

\begin{table}[!htb]
\centering
\caption{Causal interventions for C2C and DenseComm. Accuracy and $\Delta$ are reported in percent and percentage points; transitions are measured relative to Matched.}
\label{tab:causal-accuracy-interfaces}
\begingroup
\setlength{\tabcolsep}{6pt}
\scriptsize
\renewcommand{\arraystretch}{0.96}
\begin{tabular}{llrrrr}
\toprule
Dataset & Condition & Accuracy (\%) & $\Delta$ (pp) & C$\rightarrow$W & W$\rightarrow$C \\
\midrule
\multicolumn{6}{l}{\textit{C2C}} \\
ARC-C & Matched & 85.55 & -- & -- & -- \\
 & Sample & 83.20 & -2.34 & 10 & 4 \\
 & Zero & 84.77 & -0.78 & 10 & 8 \\
 & Gaussian & 82.81 & -2.73 & 14 & 7 \\
 & Swap & 82.81 & -2.73 & 14 & 7 \\
\addlinespace[1pt]
MATH-500 & Matched & 64.84 & -- & -- & -- \\
 & Sample & 65.63 & +0.78 & 9 & 10 \\
 & Zero & 66.41 & +1.56 & 10 & 12 \\
 & Gaussian & 67.97 & +3.13 & 8 & 12 \\
 & Swap & 59.38 & -5.47 & 17 & 10 \\
\addlinespace[1pt]
MMLU-Redux & Matched & 60.16 & -- & -- & -- \\
 & Sample & 63.28 & +3.13 & 11 & 15 \\
 & Zero & 64.84 & +4.69 & 12 & 18 \\
 & Gaussian & 64.84 & +4.69 & 12 & 18 \\
 & Swap & 65.63 & +5.47 & 12 & 19 \\
\midrule
\multicolumn{6}{l}{\textit{DenseComm}} \\
ARC-C & Matched & 85.16 & -- & -- & -- \\
 & Sample & 83.59 & -1.56 & 9 & 5 \\
 & Zero & 82.42 & -2.73 & 17 & 10 \\
 & Gaussian & 0.00 & -85.16 & 218 & 0 \\
 & Swap & 82.42 & -2.73 & 18 & 11 \\
\addlinespace[1pt]
MATH-500 & Matched & 67.97 & -- & -- & -- \\
 & Sample & 68.75 & +0.78 & 11 & 12 \\
 & Zero & 62.50 & -5.47 & 18 & 11 \\
 & Gaussian & 0.78 & -67.19 & 87 & 1 \\
 & Swap & 71.88 & +3.91 & 7 & 12 \\
\addlinespace[1pt]
MMLU-Redux & Matched & 64.84 & -- & -- & -- \\
 & Sample & 68.75 & +3.91 & 6 & 11 \\
 & Zero & 70.31 & +5.47 & 12 & 19 \\
 & Gaussian & 0.00 & -64.84 & 83 & 0 \\
 & Swap & 67.19 & +2.34 & 7 & 10 \\
\bottomrule
\end{tabular}
\endgroup
\end{table}

\begin{table}[!htb]
\centering
\caption{Causal interventions for Draft-KV. Accuracy and $\Delta$ are reported in percent and percentage points; transitions are measured relative to Matched.}
\label{tab:causal-accuracy-draftkv}
\begingroup
\setlength{\tabcolsep}{7pt}
\footnotesize
\begin{tabular}{llrrrr}
\toprule
Dataset & Condition & Accuracy (\%) & $\Delta$ (pp) & C$\rightarrow$W & W$\rightarrow$C \\
\midrule
\multicolumn{6}{l}{\textit{Draft-KV}} \\
ARC-C & Matched & 86.33 & -- & -- & -- \\
 & Sample & 85.55 & -0.78 & 18 & 16 \\
 & Zero & 82.03 & -4.30 & 25 & 14 \\
 & Gaussian & 84.77 & -1.56 & 19 & 15 \\
 & Swap & 73.83 & -12.50 & 43 & 11 \\
\addlinespace[1pt]
MATH-500 & Matched & 60.16 & -- & -- & -- \\
 & Sample & 58.59 & -1.56 & 14 & 12 \\
 & Zero & 69.53 & +9.38 & 10 & 22 \\
 & Gaussian & 71.09 & +10.94 & 7 & 21 \\
 & Swap & 53.13 & -7.03 & 22 & 13 \\
\addlinespace[1pt]
MMLU-Redux & Matched & 71.88 & -- & -- & -- \\
 & Sample & 72.66 & +0.78 & 12 & 13 \\
 & Zero & 70.31 & -1.56 & 12 & 10 \\
 & Gaussian & 71.88 & +0.00 & 13 & 13 \\
 & Swap & 50.00 & -21.88 & 40 & 12 \\
\bottomrule
\end{tabular}
\endgroup
\end{table}

\clearpage

\subsection{Layerwise Injection Statistics}

Tables~\ref{tab:densecomm-injection-layers}--\ref{tab:draftkv-injection-layers} report the layerwise injection strength of the trained communication interfaces. Table~\ref{tab:densecomm-injection-layers} additionally reports DenseComm's task specificity and attention mass on transmitted memory; Table~\ref{tab:c2c-injection-layers} gives the matched and Gaussian injection ratios for C2C; and Table~\ref{tab:draftkv-injection-layers} reports the injection strength and specificity at Draft-KV's four receiver injection layers.

\begin{table}[!htb]
\centering
\caption{DenseComm layerwise injection statistics. $\alpha_\ell$ is the mean receiver attention mass assigned to transmitted-memory positions, averaged over attention heads, reply positions, and examples; $\alpha_\ell^{\mathrm{gauss}}$ is defined identically after the Gaussian message intervention.}
\label{tab:densecomm-injection-layers}
\begingroup\scriptsize\setlength{\tabcolsep}{3.2pt}
\begin{tabular*}{\textwidth}{@{\extracolsep{\fill}}rrrrrr@{\hspace{10pt}}rrrrrr@{}}
\toprule
\multicolumn{6}{c}{Layers 0--13} & \multicolumn{6}{c}{Layers 14--27} \\
\cmidrule(lr){1-6}\cmidrule(lr){7-12}
$\ell$ & $\rho$ & $S$ & $\rho^{\mathrm{gauss}}$ & $\alpha$ & $\alpha^{\mathrm{gauss}}$ & $\ell$ & $\rho$ & $S$ & $\rho^{\mathrm{gauss}}$ & $\alpha$ & $\alpha^{\mathrm{gauss}}$ \\
\midrule
0 & 0.017 & 0.157 & 2.026 & 0.011 & 1.000 & 14 & 0.103 & 0.153 & 13.744 & 0.095 & 0.999 \\
1 & 0.065 & 0.091 & 1.495 & 0.037 & 0.838 & 15 & 0.089 & 0.058 & 2.076 & 0.100 & 0.964 \\
2 & 0.084 & 0.129 & 3.664 & 0.059 & 0.996 & 16 & 0.109 & 0.122 & 1.782 & 0.125 & 0.930 \\
3 & 0.128 & 0.080 & 7.518 & 0.104 & 1.000 & 17 & 0.088 & 0.117 & 1.794 & 0.100 & 0.979 \\
4 & 0.108 & 0.069 & 7.582 & 0.089 & 0.996 & 18 & 0.105 & 0.101 & 1.916 & 0.113 & 0.992 \\
5 & 0.099 & 0.027 & 3.889 & 0.069 & 0.994 & 19 & 0.132 & 0.131 & 2.840 & 0.173 & 0.999 \\
6 & 0.115 & 0.173 & 1.847 & 0.107 & 0.996 & 20 & 0.155 & 0.108 & 2.257 & 0.219 & 1.000 \\
7 & 0.098 & 0.038 & 2.463 & 0.084 & 0.990 & 21 & 0.190 & 0.086 & 3.664 & 0.283 & 1.000 \\
8 & 0.126 & 0.078 & 4.892 & 0.120 & 0.991 & 22 & 0.217 & 0.136 & 2.909 & 0.256 & 0.987 \\
9 & 0.097 & 0.098 & 2.410 & 0.104 & 0.985 & 23 & 0.201 & 0.051 & 4.354 & 0.271 & 0.991 \\
10 & 0.075 & 0.070 & 6.053 & 0.070 & 1.000 & 24 & 0.196 & 0.061 & 2.944 & 0.341 & 1.000 \\
11 & 0.077 & 0.121 & 3.092 & 0.094 & 0.891 & 25 & 0.242 & 0.062 & 5.652 & 0.294 & 1.000 \\
12 & 0.090 & 0.119 & 17.639 & 0.080 & 0.988 & 26 & 0.269 & 0.049 & 2.996 & 0.340 & 1.000 \\
13 & 0.087 & 0.142 & 6.365 & 0.081 & 1.000 & 27 & 0.282 & 0.013 & 2.531 & 0.338 & 0.984 \\
\bottomrule\end{tabular*}\endgroup\end{table}

\begin{table}[!htb]
\centering
\caption{C2C layerwise injection ratios.}
\label{tab:c2c-injection-layers}
\begingroup\footnotesize\setlength{\tabcolsep}{7pt}
\begin{tabular}{rrr@{\hspace{24pt}}rrr}
\toprule
\multicolumn{3}{c}{Layers 0--13} & \multicolumn{3}{c}{Layers 14--27} \\
\cmidrule(lr){1-3}\cmidrule(lr){4-6}
$\ell$ & $\rho$ & $\rho^{\mathrm{gauss}}$ & $\ell$ & $\rho$ & $\rho^{\mathrm{gauss}}$ \\
\midrule
0 & 0.049 & 0.049 & 14 & 0.094 & 0.112 \\
1 & 0.134 & 0.154 & 15 & 0.075 & 0.091 \\
2 & 0.112 & 0.130 & 16 & 0.069 & 0.073 \\
3 & 0.097 & 0.195 & 17 & 0.061 & 0.073 \\
4 & 0.079 & 0.080 & 18 & 0.142 & 0.119 \\
5 & 0.068 & 0.128 & 19 & 0.117 & 0.112 \\
6 & 0.075 & 0.120 & 20 & 0.127 & 0.124 \\
7 & 0.068 & 0.111 & 21 & 0.156 & 0.152 \\
8 & 0.096 & 0.110 & 22 & 0.181 & 0.184 \\
9 & 0.076 & 0.128 & 23 & 0.194 & 0.175 \\
10 & 0.072 & 0.098 & 24 & 0.218 & 0.187 \\
11 & 0.074 & 0.087 & 25 & 0.216 & 0.180 \\
12 & 0.093 & 0.114 & 26 & 0.363 & 0.315 \\
13 & 0.101 & 0.107 & 27 & 0.367 & 0.238 \\
\bottomrule\end{tabular}\endgroup\end{table}

\begin{table}[!htb]
\centering
\caption{Draft-KV layerwise injection statistics.}
\label{tab:draftkv-injection-layers}
\begingroup\footnotesize\setlength{\tabcolsep}{9pt}
\begin{tabular}{rrrr}
\toprule
Layer & $\rho$ & $S$ & $\rho^{\mathrm{gauss}}$ \\
\midrule
16  & 0.922 & 0.135 & 0.191 \\
19  & 0.635 & 0.166 & 0.108 \\
21  & 0.845 & 0.384 & 0.294 \\
23  & 1.225 & 0.360 & 0.396 \\
\bottomrule\end{tabular}\endgroup
\end{table}

\clearpage

\subsection{Final-Agent Attention Allocation}

Figure~\ref{fig:attention_share} visualizes the final-agent attention-allocation analysis, and Table~\ref{tab:latentmas-attention-layers} reports its layerwise numerical values.
\begin{table}[!htb]
\centering
\caption{LatentMAS attention allocation by receiver layer on 512 mixed set. Values are equal-weight means over 512 examples and report the fraction of final-agent output-token attention assigned to the prompts and latent states of previous agents, the final agent prompt, and previously generated final-agent output tokens. Heads and output tokens are averaged within each example before averaging examples.}
\label{tab:latentmas-attention-layers}
\begingroup\scriptsize\setlength{\tabcolsep}{3.8pt}
\begin{tabular*}{\textwidth}{@{\extracolsep{\fill}}rrrrr@{\hspace{12pt}}rrrrr@{}}
\toprule
\multicolumn{5}{c}{Layers 0--13} & \multicolumn{5}{c}{Layers 14--27} \\
\cmidrule(lr){1-5}\cmidrule(lr){6-10}
$\ell$ & Prev. prompt & Prev. latent & Final prompt & Final output & $\ell$ & Prev. prompt & Prev. latent & Final prompt & Final output \\
\midrule
0 & 0.071 & 0.138 & 0.094 & 0.696 & 14 & 0.316 & 0.138 & 0.069 & 0.478 \\
1 & 0.255 & 0.048 & 0.147 & 0.550 & 15 & 0.336 & 0.132 & 0.054 & 0.478 \\
2 & 0.191 & 0.037 & 0.110 & 0.662 & 16 & 0.325 & 0.132 & 0.063 & 0.480 \\
3 & 0.526 & 0.236 & 0.048 & 0.191 & 17 & 0.370 & 0.109 & 0.069 & 0.452 \\
4 & 0.391 & 0.193 & 0.051 & 0.365 & 18 & 0.340 & 0.117 & 0.049 & 0.495 \\
5 & 0.412 & 0.207 & 0.035 & 0.346 & 19 & 0.391 & 0.114 & 0.054 & 0.441 \\
6 & 0.351 & 0.154 & 0.072 & 0.423 & 20 & 0.506 & 0.136 & 0.046 & 0.312 \\
7 & 0.372 & 0.170 & 0.061 & 0.396 & 21 & 0.587 & 0.115 & 0.052 & 0.246 \\
8 & 0.402 & 0.177 & 0.083 & 0.337 & 22 & 0.548 & 0.091 & 0.057 & 0.304 \\
9 & 0.398 & 0.165 & 0.071 & 0.366 & 23 & 0.644 & 0.079 & 0.032 & 0.246 \\
10 & 0.318 & 0.133 & 0.072 & 0.477 & 24 & 0.692 & 0.076 & 0.037 & 0.194 \\
11 & 0.330 & 0.138 & 0.072 & 0.460 & 25 & 0.716 & 0.064 & 0.045 & 0.175 \\
12 & 0.343 & 0.166 & 0.079 & 0.412 & 26 & 0.660 & 0.078 & 0.058 & 0.204 \\
13 & 0.266 & 0.107 & 0.074 & 0.553 & 27 & 0.715 & 0.042 & 0.036 & 0.207 \\
\bottomrule\end{tabular*}\endgroup\end{table}

\clearpage

\subsection{KVComm Evidence Attention}
Table~\ref{tab:kvcomm-evidence-attention-layers} reports the share of query attention assigned to supporting-evidence tokens at each KVComm layer, both when all layers are retained and under the calibrated half-layer setting.
\begin{table}[!htb]
\centering
\caption{KVComm query attention assigned to supporting-evidence tokens on the fixed 32-example HotpotQA cohort. ``Full'' retains all 36 layers; $r=0.5$ reports the 19 retained layers under the calibrated half-layer setting. Parentheses give the 95\% bootstrap interval for Full. The support-token share under uniform attention over all evidence tokens is 0.145.}
\label{tab:kvcomm-evidence-attention-layers}
\begingroup\scriptsize\setlength{\tabcolsep}{5pt}
\begin{tabular*}{\textwidth}{@{\extracolsep{\fill}}rrrr@{\hspace{16pt}}rrrr@{}}
\toprule
\multicolumn{4}{c}{Layers 0--17} & \multicolumn{4}{c}{Layers 18--35} \\
\cmidrule(lr){1-4}\cmidrule(lr){5-8}
$\ell$ & Full & 95\% CI & $r=0.5$ & $\ell$ & Full & 95\% CI & $r=0.5$ \\
\midrule
0 & 0.141 & [0.121, 0.163] & 0.141 & 18 & 0.327 & [0.290, 0.364] & 0.258 \\
1 & 0.163 & [0.144, 0.182] & -- & 19 & 0.339 & [0.302, 0.377] & 0.283 \\
2 & 0.171 & [0.147, 0.198] & 0.167 & 20 & 0.395 & [0.353, 0.438] & 0.335 \\
3 & 0.167 & [0.141, 0.196] & 0.168 & 21 & 0.414 & [0.374, 0.454] & 0.376 \\
4 & 0.155 & [0.128, 0.185] & 0.154 & 22 & 0.325 & [0.293, 0.357] & -- \\
5 & 0.156 & [0.130, 0.184] & 0.154 & 23 & 0.409 & [0.366, 0.451] & -- \\
6 & 0.156 & [0.130, 0.183] & 0.155 & 24 & 0.393 & [0.352, 0.434] & 0.418 \\
7 & 0.307 & [0.281, 0.333] & -- & 25 & 0.255 & [0.218, 0.292] & -- \\
8 & 0.208 & [0.189, 0.228] & -- & 26 & 0.298 & [0.261, 0.335] & 0.323 \\
9 & 0.258 & [0.237, 0.280] & 0.263 & 27 & 0.228 & [0.197, 0.261] & 0.240 \\
10 & 0.210 & [0.190, 0.230] & -- & 28 & 0.311 & [0.273, 0.348] & -- \\
11 & 0.224 & [0.207, 0.241] & -- & 29 & 0.339 & [0.301, 0.377] & 0.380 \\
12 & 0.226 & [0.209, 0.243] & -- & 30 & 0.247 & [0.211, 0.287] & -- \\
13 & 0.314 & [0.285, 0.343] & 0.290 & 31 & 0.269 & [0.236, 0.303] & -- \\
14 & 0.253 & [0.227, 0.279] & -- & 32 & 0.266 & [0.230, 0.304] & -- \\
15 & 0.319 & [0.289, 0.349] & -- & 33 & 0.293 & [0.262, 0.325] & 0.342 \\
16 & 0.271 & [0.247, 0.296] & 0.219 & 34 & 0.278 & [0.248, 0.309] & -- \\
17 & 0.336 & [0.299, 0.375] & 0.249 & 35 & 0.194 & [0.174, 0.215] & -- \\
\bottomrule\end{tabular*}\endgroup\end{table}